\documentclass{article}

\usepackage{PRIMEarxiv}

\usepackage[utf8]{inputenc} 
\usepackage[T1]{fontenc}    
\usepackage{hyperref}       
\usepackage{url}            
\usepackage{booktabs}       
\usepackage{amsfonts}       
\usepackage{nicefrac}       
\usepackage{microtype}      
\usepackage{lipsum}
\usepackage{fancyhdr}       
\usepackage{graphicx}       
\usepackage{amsmath}
\usepackage{color}
\graphicspath{{media/}}     

\title{GeneScholar: an LLM-driven gene summarization tool for biomedical research}

\author{
  Wuchao Liu \\
  School of Computer Science and Technology \\
  Tongji University \\
  Shanghai, 201804, China \\
  \texttt{wuchaoliu@tongji.edu.cn} \\
  \And
  Jihong Guan\thanks{Corresponding authors.} \\
  School of Computer Science and Technology \\
  Tongji University \\
  Shanghai, 201804, China \\
  \texttt{jhguan@tongji.edu.cn} \\
  \And
  Shuigeng Zhou$^{*}$ \\
  College of Computer Science and Artificial Intelligence \\
  Fudan University \\
  Shanghai, 200438, China \\
  \texttt{sgzhou@fudan.edu.cn}
}

\begin{document}
\maketitle

\begin{abstract}
Currently, biomedical research increasingly depends on synthesizing gene knowledge scattered across the rapidly expanding biomedical literature. Expert-curated resources can provide valuable gene annotations and summaries, but manual curation often struggles to keep pace with the growing volume of new data. Existing AI-based methods also have their limitations. Ontology-based approaches are constrained by incomplete annotations, sequence-based models cannot provide explicit references to the biomedical literature, and the results of task-specific models are difficult to update and trace. This paper presents GeneScholar, a new LLM-driven tool that synthesizes gene knowledge from publicly available biomedical literature to support a wide range of downstream biomedical research. GeneScholar prioritizes gene-relevant articles and uses three independent instances of the same general-purpose LLM to extract, verify, and aggregate gene knowledge without task-specific fine-tuning. The results are then organized into a coherent summary for each gene, in which each statement is associated with its supporting sources. These summaries can be further embedded into semantically rich representations for diverse gene-related biomedical research tasks. Applied to 19,323 human genes, GeneScholar aggregated dispersed gene knowledge at scale, creating a valuable resource for biomedical research. Compared with expert-curated gene summaries from the authoritative databases NCBI Gene and UniProt, GeneScholar-generated summaries received higher overall-quality indicators evaluated by LLMs. The embeddings of GeneScholar-generated summaries consistently outperformed those derived from expert-curated database summaries across a range of downstream tasks, including gene–gene and protein–protein interaction prediction on four datasets, survival prediction in four disease cohorts, and a series of cell-type and cell-state analyses across two single-cell datasets. Together, these results establish GeneScholar as an effective, efficient, and traceable automated tool for biomedical research. GeneScholar and all generated summaries are freely available at \url{https://genescholar.pages.dev/}.
\end{abstract}


\section{Introduction}

Knowledge of gene function, expression patterns, and phenotypic associations is fundamental to biological and biomedical research. A coherent understanding of genes provides a basis for interpreting experimental findings and formulating further investigation questions. Individual studies, however, typically examine particular aspects of a given gene within specific experimental systems, biological contexts, or study cohorts. The same gene may be reported as essential in one cell line but dispensable in another, or associated with a phenotype in one cohort but not replicated in another~\cite{tsherniak2017defining}. Therefore, obtaining a comprehensive view of any gene requires collecting relevant sources and synthesizing the findings in all related studies~\cite{gobeill2020sib,wei2013pubtator}. As the biomedical literature continues to expand rapidly, maintaining the up-to-date and coherent knowledge of individual genes is becoming increasingly important yet challenging~\cite{lu2011pubmed,arnaboldi2026ai}.

To address this challenge, consolidated gene-level summaries have been proposed to synthesize findings dispersed across the literature and make them accessible for diverse research purposes. Expert curation has long been used to produce such summaries, with domain specialists manually reviewing related publications, evaluating reported findings, and selecting the most relevant ones for inclusion~\cite{hirschman2012text,holinski2020biocuration,gene2026gene}. NCBI Gene, an authoritative resource for gene-specific information, provides expert-curated summaries, each integrating findings from multiple studies into a single gene-centric narrative~\cite{maglott2005entrez,brown2015gene}. By contrast, UniProt (the Universal Protein Knowledgebase) incrementally assembles expert-curated annotations into separate,  topic-specific blocks covering protein function, subcellular location, and post-translational modification~\cite{uniprot2018uniprot}. Within each block, individual annotations are accompanied by literature citations that identify the supporting publications. Taken together, NCBI Gene and UniProt highlight two complementary requirements for organizing gene knowledge: coherent gene-level synthesis and explicit links between individual statements and the supporting publications. This expert-driven process yields authoritative, carefully vetted content. Both resources, however, rely on labor-intensive manual curation, which is costly and time-consuming, thereby limiting information coverage and delaying the incorporation of new findings~\cite{howe2008future,lee2018scaling,wood2026empowering}.

Several lines of AI-based research have sought to generate gene summaries automatically. Early efforts used structured ontology annotations, such as those from the Gene Ontology~\cite{ashburner2000gene} and Disease Ontology~\cite{schriml2022human}, together with template-based sentence assembly to produce standardized summaries across multiple model organisms at scale~\cite{kishore2020automated}. Subsequent extensions within WormBase~\cite{sternberg2024wormbase} broadened coverage to genes lacking curated annotations by transferring functional statements from orthologous genes and incorporating large-scale expression and interaction data~\cite{kishore2024expanding}. Although these approaches automate summary generation, their coverage and their ability to incorporate new findings remain constrained by the manual curation of the underlying annotations. A complementary line of work has pursued the generation of summaries directly from the literature by retrieving publications relevant to each given gene and extracting representative sentences~\cite{ling2007generating,jin2009towards}; the resulting summaries, however, are essentially lists of extracted sentences that contain the gene name but omit relevant findings~\cite{kishore2020automated}. Large language models (LLMs) have created new opportunities to move beyond extractive summarization towards generative synthesis. GeneSum~\cite{chen2024genesum} searches publications for a target gene, extracts informative sentences using curated Gene Ontology annotations, and generates a summary with a fine-tuned LLM. This design enables automatic synthesis from the literature, but the generated summaries do not retain explicit links to their source publications. Its reliance on model-specific fine-tuning also means that adaptation to a different backbone requires additional training. GeneChat~\cite{dhanasekar2025genechat} takes a different approach, generating free-form functional descriptions directly from genomic sequence without using the literature or annotations. Although this sequence-driven design extends coverage to genes with limited literature, its descriptions are not grounded in supporting publications and primarily concern molecular function. Therefore, there remains a gap to synthesize dispersed findings directly from the literature into coherent, comprehensive gene summaries with each statement verified against and linked to its source sentences at scale, without relying on curated annotations or model-specific fine-tuning.

Motivated by these observations, we present GeneScholar, an LLM-driven tool that automatically synthesizes gene knowledge from publicly available biomedical literature by combining multi-view literature selection with a factored, claim-level synthesis workflow. For each target gene, GeneScholar first constructs a gene-specific literature corpus, and ranks publications in terms of gene relevance, bibliometric signals, and citation-network structure to select source materials for synthesis. Three separate instances of the same general-purpose LLM then respectively perform extraction, verification and aggregation of gene-related findings. The extractor decomposes each selected article's title and abstract into atomic gene-relevant claims and pairs each claim with the supporting sentence(s). The verifier evaluates each claim against its paired source text and removes claims that are not directly supported. The aggregator organizes the verified claims into a coherent narrative, allowing each summary sentence to synthesize evidence from several publications while retaining its mapping to the underlying claims and source sentences. All the three components are defined via prompts rather than task-specific fine-tuning, allowing GeneScholar to be configured with different backbone models. Newly published literature can be incorporated by regenerating summaries without retraining any component.

Using GeneScholar, we generated evidence-linked summaries for 19,323 human genes. In source-blinded evaluations with three LLMs, these summaries received higher overall-quality scores than the expert-curated summaries from NCBI Gene and UniProt. Textual embeddings derived from GeneScholar summaries outperformed their database-derived counterparts in gene–gene and protein–protein interaction prediction across four datasets and three encoding models. They also generally performed best in cell-type and cell-state analyses on two single-cell datasets, and in survival prediction in four disease cohorts. Taken together, these results establish GeneScholar as an effective, efficient, and traceable automated tool for biomedical research.

\section{Results}

\subsection{GeneScholar Overview}

\begin{figure}[htbp]
    \centering
    \includegraphics[
        width=\textwidth,
        height=0.58\textheight,
        keepaspectratio
    ]{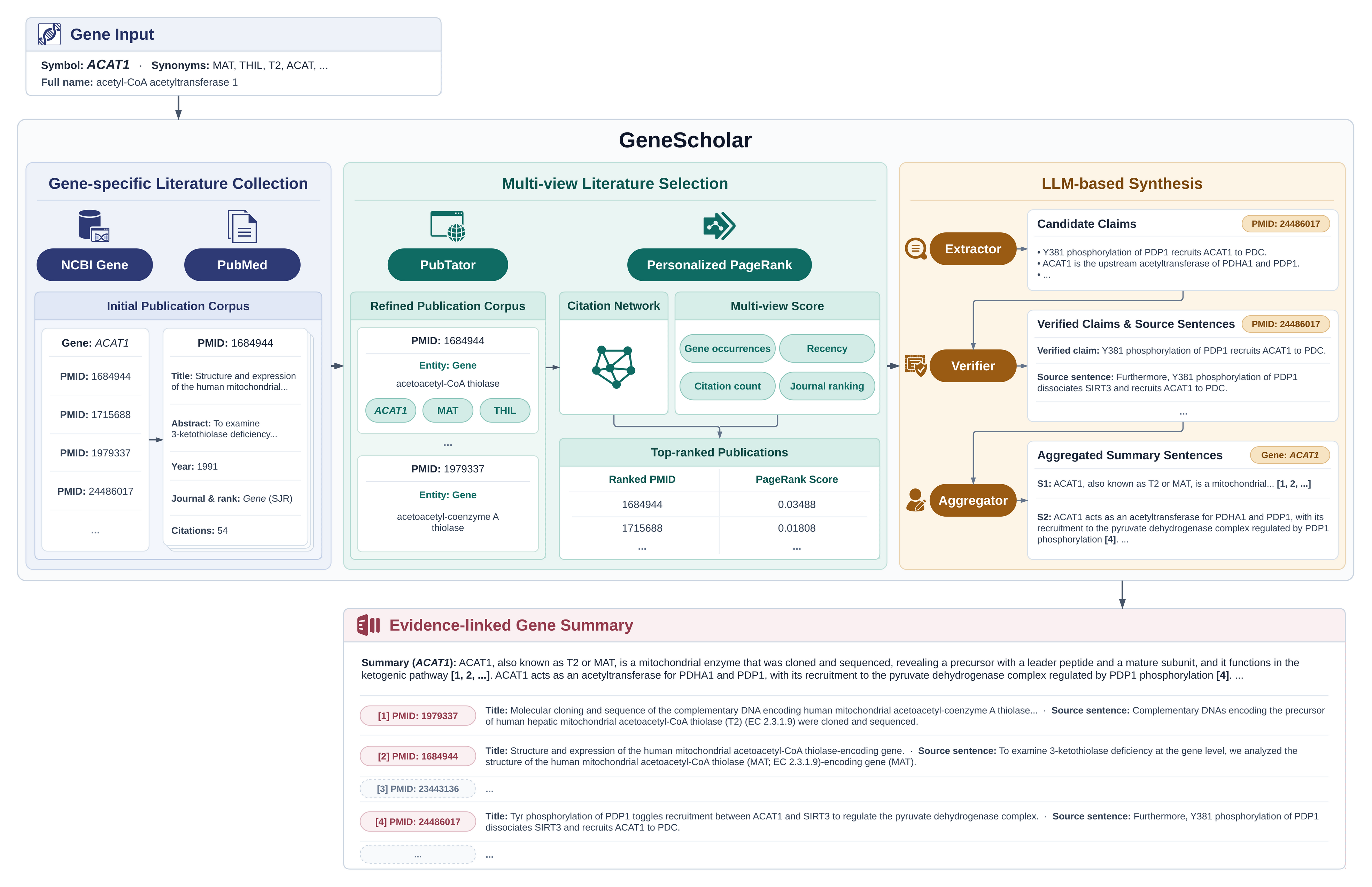}
    \caption{\textbf{Overview of GeneScholar.}
    Given a target gene, GeneScholar generates an evidence-linked summary through a three-phase pipeline, illustrated here with \textit{ACAT1}. In \textit{gene-specific literature collection}, publications linked to the gene in NCBI Gene are retrieved together with their titles, abstracts, and metadata to form an initial publication corpus. In \textit{multi-view literature selection}, PubTator filters this corpus for explicit gene mentions to obtain a refined publication corpus, and personalized PageRank combines the citation network with multi-view scores to rank and select publications for synthesis. In \textit{LLM-based synthesis}, the extractor decomposes the selected publications into candidate claims, the verifier retains claims supported by the source texts, and the aggregator groups the verified claims into summary sentences. The resulting summary links each sentence to its supporting PubMed identifiers (PMIDs) and source sentences.}
    \label{fig:genescholar}
\end{figure}

GeneScholar consolidates gene knowledge dispersed across the biomedical literature to support diverse biomedical research tasks. Given a gene, it generates an evidence-linked summary through a three-phase pipeline: \textit{gene-specific literature collection}, \textit{multi-view literature selection}, and \textit{LLM-based synthesis} (Fig.~\ref{fig:genescholar}). To support traceability, GeneScholar links each summary sentence to its source texts in supporting publications. An example of a GeneScholar summary with sentence-level evidence links is given in Supplementary Tables~S1 and~S2.

Given a target gene, GeneScholar first performs \textit{gene-specific literature collection} to construct an \textit{initial publication corpus} relevant to the gene. With the official gene symbol (the standardized short gene name, e.g., the symbol of tumor protein p53 is \textit{TP53}), GeneScholar retrieves publications linked to the gene in NCBI Gene where the links are established through manual literature curation or imported from existing sequence and annotation databases~\cite{brown2015gene,islamaj2025assessing}. Publication titles and abstracts are used as the source texts, and each publication is associated with bibliographic, journal-ranking, and citation metadata from public resources.

Next, GeneScholar applies \textit{multi-view literature selection} to identify publications most relevant to the gene. This process consists of three steps. First, it filters the initial publication corpus using PubTator~\cite{wei2024pubtator}, a text-mining resource that recognizes and normalizes biomedical entities, to obtain a \textit{refined publication corpus}. A publication is retained only if PubTator explicitly identifies the gene in its title or abstract. Second, a \textit{citation network} is constructed from the refined publications. For each gene, retained publications form the nodes of the citation network, and citation relationships among them form the edges. Because no single bibliometric indicator fully captures the importance of a publication~\cite{bollen2009principal}, GeneScholar assigns each publication a multi-view score that integrates target-gene occurrences, recency, citation count, and journal-ranking indicators. To fuse these signals with citation structure, GeneScholar applies personalized PageRank to the citation network~\cite{brin1998anatomy,chen2007finding}, using the normalized multi-view scores as the personalization vector. This procedure propagates publication importance through the citation network while preserving the multi-view scores as publication-level priors. Third, a fixed number of top-ranked publications (e.g., top-10) are selected as the final source publications used for summary generation.

Finally, \textit{LLM-based synthesis} generates the gene summary from selected publications. Prior work has shown that long-form responses generated by LLMs often lack complete citation support~\cite{gao2023enabling}. The factual precision of such text can be assessed by decomposing it into atomic claims and checking each claim against a knowledge source~\cite{min2023factscore}. GeneScholar therefore separates extraction, verification, and aggregation of gene claims, so that candidate claims are verified before any summary sentence is formed. Three separate instances of the same general-purpose LLM perform the three roles, respectively, each defined by a dedicated prompt, without task-specific fine-tuning. Specifically, the \textit{extraction LLM (or extractor)} decomposes each publication's title and abstract into candidate atomic claims relevant to the gene and pairs each claim with its source sentence(s) and the corresponding publication. \textit{The verification LLM (or verifier)} compares each candidate claim with its source title and abstract and retains only claims supported by the source publications. Following the principle of factored verification~\cite{dhuliawala2024chain}, the verifier receives no context from the extraction step. The \textit{aggregation LLM (or aggregator)} groups the verified claims into a sequence of summary sentences. For each sentence, it maintains an explicit mapping to the underlying claims and, through those claims, to their source sentences. These sentences are then concatenated to form the final coherent summary. 

Together, the three phases above enable GeneScholar to generate gene summaries with explicit sentence-level links to the supporting literature.

\subsection{GeneScholar efficiently generates traceable gene summaries with sentence-level evidence links at scale}
We applied GeneScholar to 42,378 human genes approved by the HUGO Gene Nomenclature Committee (HGNC)~\cite{seal2026genenames}.
Of these target genes, only 32,230 obtained an \textit{initial publication corpus} through the \textit{gene-specific literature collection} phase. And in the \textit{multiview literature selection} phase, after PubTator filtering, the number of genes with a \textit{refined publication corpus} was 19,326.
Ultimately, 19,323 of these genes received summaries with sentence-level evidence links after the \textit{LLM-based synthesis} phase, forming \textit{the summarized gene set}, whereas no summary was produced for the remaining three genes.
Further examination indicated this was because their refined publications provided no clear evidence for them, owing to incorrect or ambiguous PubTator matches.
Details of these three genes are given in Supplementary Table~S3.

\begin{figure}[htbp]
    \centering
    \includegraphics[
        width=\textwidth
    ]{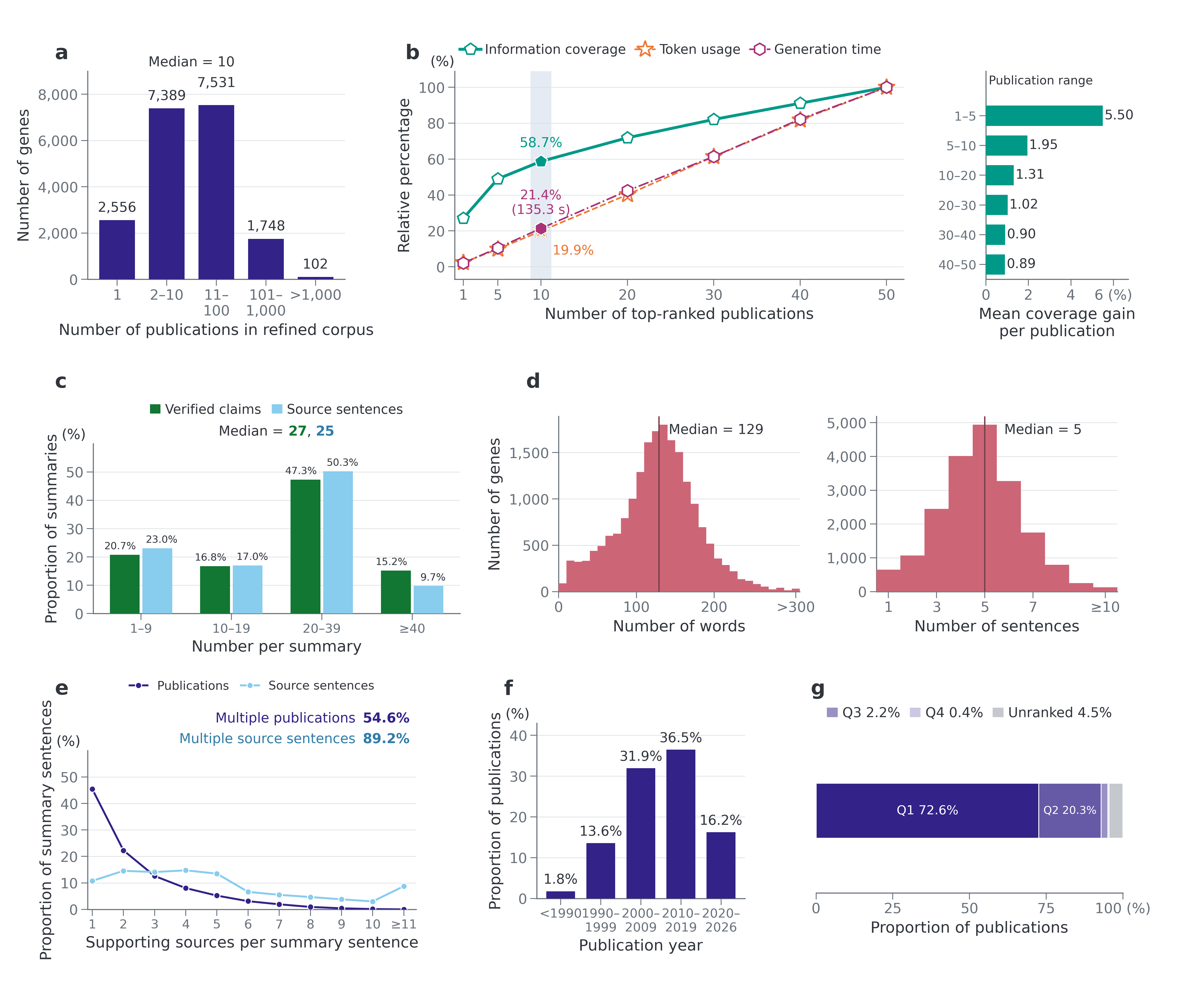}
\caption{\textbf{GeneScholar efficiently generates evidence-linked gene summaries at scale.}
\textbf{a}, Distribution of genes by the number of publications in their refined publication corpora.
\textbf{b}, Evaluation of information coverage and computational cost at seven discrete input sizes from 1 to 50 publications for 100 genes. Left, information coverage, token usage, and generation time relative to the 100\% baseline at 50 input publications. Right, mean information coverage gain per publication across ranges of input publications. For each range, the mean gain is calculated by dividing the coverage increase in percentage points by the increase in the number of input publications.
\textbf{c}, Distributions of the numbers of verified claims and distinct source sentences per summary.
\textbf{d}, Distributions of summary length in words (left) and sentences (right).
\textbf{e}, Distributions of the numbers of distinct publications and source sentences supporting each summary sentence.
\textbf{f}, Distribution of unique input publications by publication year.
\textbf{g}, Distribution of unique input publications by SCImago Journal Rank (SJR) quartile.}
    \label{fig:litgenesum-corpus}
\end{figure}

The number of refined publications varied widely across genes (Fig.~\ref{fig:litgenesum-corpus}a).
2,556 genes had only one refined publication, whereas some well-studied genes had hundreds or thousands, and the count for \textit{TP53} reached 10,425.
Such large numbers of publications would substantially inflate the computational cost of literature synthesis, posing a practical challenge to summary generation.
We therefore set a limit of ten input publications (i.e., top-10) for summary generation after the personalized PageRank operation, which corresponded to the median number of refined publications per gene.
For the 9,381 genes whose size of refined publication corpora exceeded this limit, personalized PageRank selected the top-10 publications, whereas all refined publications were used for the remaining genes.

To determine whether the limit of top-10 publications was appropriate, we evaluated the information coverage of generated summaries and the computational cost for summary generation as the number of input refined publications varied.
We randomly selected 100 genes with at least 50 publications in their refined publication corpora and generated summaries using varying numbers of top-ranked publications as input.
Computational cost was measured by token usage and generation time, and information coverage was evaluated using a reference-based metric inspired by prior approaches~\cite{nenkova2004evaluating,liu2023revisiting}.
Specifically, using the verified claims extracted from the top 50 publications as the reference, we measured how much information was captured when fewer publications were used.
Details of the information coverage and computational cost analyses are provided in the Methods section.
As shown in Fig.~\ref{fig:litgenesum-corpus}b, information coverage increased with input size but showed diminishing marginal gains, whereas token usage and generation time increased approximately linearly.
Accordingly, the ten-publication limit provides a practical balance between information coverage and computational cost.
With ten input publications, the mean generation time was 135.3s per gene (Fig.~\ref{fig:litgenesum-corpus}b), whereas previous studies reported that manual gene-centered literature review and summary curation required hours per gene~\cite{shimoyama2009rat,antonazzo2020building}.
GeneScholar is therefore an efficient tool for automated gene-summary generation, reducing the time required per gene from hours to minutes.

Beyond serving as an automated tool for biomedical research, GeneScholar yields summaries that constitute a resource of traceable gene knowledge.
Rather than simply reproducing or concatenating sentences from the literature, these summaries condense and integrate multiple findings across publications. In the
LLM-based synthesis phase, GeneScholar drew on a median of 27 verified claims and a median of 25 distinct source sentences (Fig.~\ref{fig:litgenesum-corpus}c), generating summaries with a median length of only 5 sentences and a median word count of 129 (Fig.~\ref{fig:litgenesum-corpus}d).
Further analysis showed that, among all summary sentences, 89.2\% were supported by at least two distinct source sentences and 54.6\% drew on multiple publications (Fig.~\ref{fig:litgenesum-corpus}e).
These summaries were built on high-quality literature from both earlier and recent years.
The input publications spanned a broad temporal range and included a substantial share published since 2020 (Fig.~\ref{fig:litgenesum-corpus}f), enabling the summaries to incorporate knowledge from recent studies.
In addition, most of these publications appeared in top-quartile (Q1) journals according to the SCImago Journal Rank (Fig.~\ref{fig:litgenesum-corpus}g), providing a reliable literature base for knowledge synthesis.
Taken together, these results characterize  GeneScholar's summaries as a resource that condenses temporally broad and reliable source literature into compact, evidence-linked gene knowledge.

\subsection{GeneScholar produces higher-quality gene summaries than curated databases}

To assess the quality of GeneScholar's summaries, we compared them with expert-curated summaries from both NCBI Gene and UniProt.
As summaries of these three sources differ in scope, length, and structure, we did not treat either NCBI Gene or UniProt as a gold-standard reference and therefore did not rely on traditional metrics such as ROUGE~\cite{lin2004rouge} or BLEU~\cite{papineni2002bleu}, which would primarily measure lexical overlap with a designated reference rather than provide a fair comparison of summary quality.
Prior work in both general-domain and biomedical summarization has shown that multidimensional LLM-based evaluations align more closely with human judgments than reference-based metrics do~\cite{liu2023g,lee2024unisumeval,hijazi2024using}.
Motivated by these studies, we developed a rubric-based LLM evaluation framework to assess each summary across multiple dimensions.
To avoid bias to any specific evaluator, we used DeepSeek-R1, GLM-5.1, and Kimi-K2.6 as evaluators from three different LLM families.
Each evaluator scored every summary from 1 to 10 on five dimensions: Coverage, Granularity, Structure, Contextualization, and Actionability.
Definitions and scoring criteria for these dimensions are given in Supplementary Table~S4.
For each summary, we computed each evaluator's Overall score as the mean of the five dimension scores and then averaged the three evaluators' scores to obtain the final Overall score used in subsequent quality comparisons.

\begin{figure}[htbp]
    \centering
    \includegraphics[
    width=\textwidth,
    height=0.58\textheight,
    keepaspectratio
]{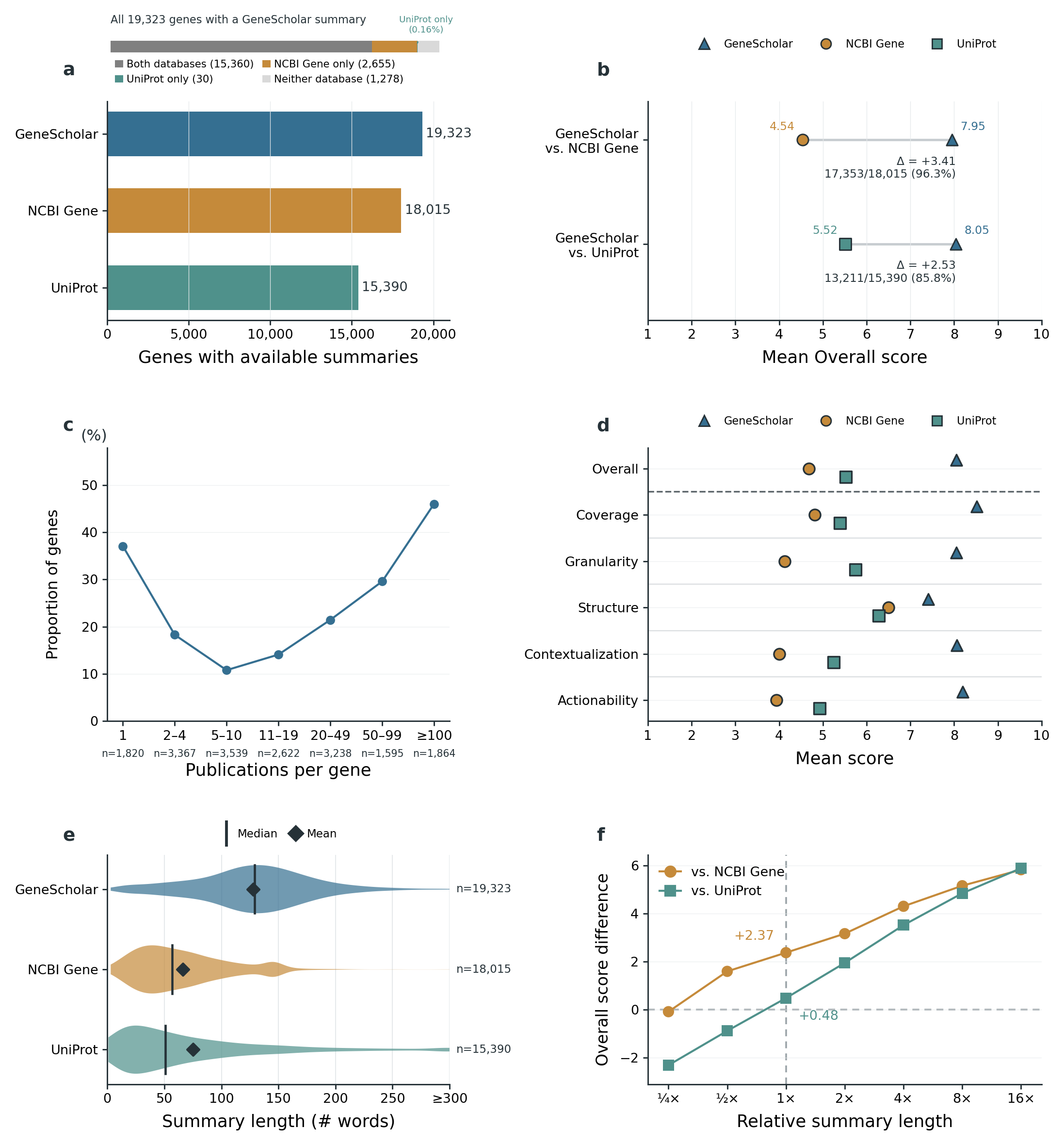}
    \caption{\textbf{GeneScholar generates higher-quality gene summaries than curated databases.}
    \textbf{a}, Summary availability across GeneScholar, NCBI Gene, and UniProt within the summarized gene set. The stacked strip shows the proportions of genes with summaries from both curated databases, NCBI Gene only, UniProt only, or neither database; the bars show the number of genes with an available summary from each source.
    \textbf{b}, Pairwise comparisons of mean Overall scores between GeneScholar and each curated database. Because each comparison includes only genes with an available summary in the corresponding database, GeneScholar's mean Overall score differs between the two comparisons. $\Delta$ denotes GeneScholar's mean score advantage over the compared database, and the fraction gives the number of genes for which GeneScholar outperformed the database out of the total number of genes included in the comparison.
    \textbf{c}, Proportion of genes for which the three evaluators did not unanimously rank GeneScholar first, grouped by the number of publications in each gene's refined publication corpus. For each evaluator, summaries sharing the highest Overall score were assigned first place. Here, $n$ denotes the total number of genes with at least one available curated summary in each publication group and serves as the denominator.
    \textbf{d}, Mean Overall and dimension-specific scores across the three sources for the common set of 15,360 genes.
    \textbf{e}, Distributions of summary length in words across all available summaries from the three sources. Vertical lines and diamonds indicate medians and means, respectively; $n$ denotes the number of available summaries from each source.
    \textbf{f}, Mean Overall score differences between GeneScholar and each curated database across relative summary length, which is calculated as the ratio of GeneScholar summary word count to database summary word count. For each database, genes were divided into the seven labeled relative-length groups, and the $1\times$ group represents similar summary lengths. Each point shows the group mean score difference, defined as the GeneScholar score minus the database score.}
    \label{fig:summary-comparison}
\end{figure}

Of the 19,323 genes in the summarized gene set, 1,278 had no summary in both curated databases.
Among the other 18,045 genes, NCBI Gene provided summaries for 18,015 and UniProt for 15,390; 15,360 of these genes were covered by both databases, forming a common set (Fig.~\ref{fig:summary-comparison}a).
For each curated database, we compared its summaries with the corresponding summaries generated by GeneScholar.
In both comparisons, GeneScholar summaries received higher Overall scores for a large majority of genes (Fig.~\ref{fig:summary-comparison}b).
Specifically, compared with NCBI Gene, GeneScholar scored higher for 17,353 of the 18,015 genes (96.3\%) and achieved a mean advantage of 3.41 points; 
compared with UniProt, GeneScholar scored higher for 13,211 of the 15,390 genes (85.8\%) and achieved a mean advantage of 2.53 points.
Further evaluator-specific analysis showed that all the three evaluators consistently assigned higher mean Overall scores to GeneScholar's summaries than to summaries from either curated database (Supplementary Fig.~S1).
These results show that GeneScholar extends summary availability to genes lacking expert-curated summaries and outperforms both databases in summary quality across the genes they cover.

As GeneScholar builds its summaries by synthesizing knowledge from the literature, differences in the amount of available literature may affect the quality of generated summaries relative to curated databases.
To investigate this association, we identified 4,064 genes for which the three evaluators did not unanimously rank GeneScholar first (Supplementary Table~S5) and examined how the proportion of these genes varied with the number of publications in each gene's refined publication corpus.
This proportion was high for genes with only one publication, decreased to a minimum around ten publications, and rose again as the number of publications increased further, forming a U-shaped curve (Fig.~\ref{fig:summary-comparison}c).
This pattern suggests that GeneScholar's advantage weakened when the literature was either sparse or extensive.
When the literature is sparse, insufficient evidence may constrain the knowledge in the generated summaries. On the contrary, 
when the literature is extensive, well-studied genes may already have more mature database summaries, and the top-10 publication limit may restrict the knowledge available for synthesis by GeneScholar.
Conversely, GeneScholar's advantage over curated databases was most consistent for genes with a moderate research base, for which sufficient evidence is available for synthesis whereas existing curated summaries are less comprehensive.

Next, to enable a direct comparison across all three sources, we evaluated their summaries on the common set of 15,360 genes.
As shown in Fig.~\ref{fig:summary-comparison}d, GeneScholar summaries achieved the best score on all dimensions, and UniProt summaries generally ranked above those from NCBI Gene.
GeneScholar's advantage over each curated database was most distinct for Actionability and least pronounced for Structure.
Whereas Actionability depends primarily on extracting and integrating information across publications, Structure mainly concerns prose organization, which human curators can handle well.
This result therefore indicates that GeneScholar's main strength over curated databases lies in cross-publication knowledge synthesis rather than text organization alone.
In terms of summary length, GeneScholar summaries were longer on average than those from either curated database (Fig.~\ref{fig:summary-comparison}e), allowing them to incorporate more knowledge from the literature.
Consistent with this, GeneScholar's quality advantage increased with relative summary length (Fig.~\ref{fig:summary-comparison}f).
Notably, even at similar summary lengths, GeneScholar achieved a higher mean Overall score than NCBI Gene and performed on par with UniProt, indicating that its quality advantage was not attributable solely to longer summaries.
Together, these results demonstrate that GeneScholar generates high-quality gene summaries that compare favorably with expert-curated database summaries.

\subsection{GeneScholar generates gene summaries rich in biological knowledge for diverse downstream tasks}
Having shown that GeneScholar summaries are of higher quality than curated database summaries, we next investigated whether they capture richer biological knowledge that can support diverse biomedical research tasks.
GenePT has demonstrated that language-model embeddings of gene summaries can represent biologically meaningful information~\cite{chen2025simple}.
Here, we compared GeneScholar, NCBI Gene, and UniProt summaries by evaluating the effectiveness of their embeddings across multiple downstream biological tasks, including molecular interaction prediction, single-cell analysis, and patient survival prediction.
To reduce potential bias from any single model, we generated these summary-based gene representations with three different embedding models: BioMedLM~\cite{bolton2024biomedlm}, BioMistral~\cite{labrak2024biomistral}, and Qwen3-Embedding~\cite{zhang2025qwen3}.

\subsubsection{GeneScholar summaries are effective in gene-level interaction prediction}

Gene summaries imply associations among genes through explicit links based on shared pathways, gene families, or Gene Ontology (GO) annotations~\cite{ashburner2000gene,mi2019panther}, and implicit links suggested by related functions, disease roles, or tissue expression patterns~\cite{goh2007human,greene2015understanding}.
We therefore compared GeneScholar, NCBI Gene, and UniProt summaries on gene-level interaction prediction tasks.

\begin{figure}[htbp]
    \centering
    \includegraphics[width=\textwidth]{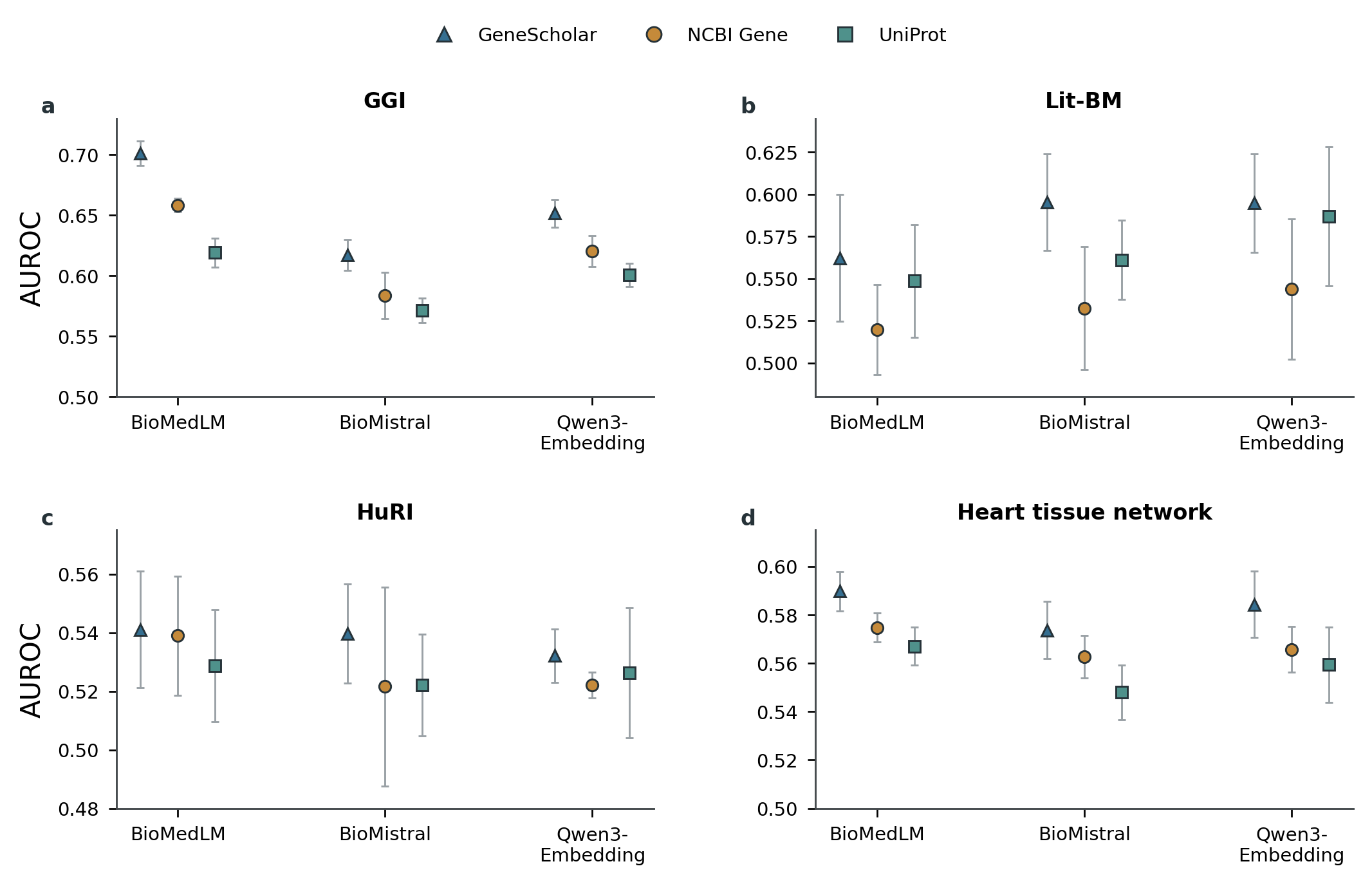}
    \caption{\textbf{GeneScholar summaries achieve the highest interaction-prediction performance across four benchmarks.}
    \textbf{a--d}, Interaction-prediction performance, measured by AUROC, on GGI (\textbf{a}), Lit-BM (\textbf{b}), HuRI (\textbf{c}), and the heart tissue-specific functional interaction network (\textbf{d}) using BioMedLM, BioMistral, and Qwen3-Embedding. Points and error bars show the mean $\pm$ s.d. of the AUROC across five-fold cross-validation. Blue triangles, ochre circles, and teal squares denote results based on GeneScholar, NCBI Gene, and UniProt summaries, respectively. Y-axis ranges differ among panels.}
    \label{fig:interaction_prediction}
\end{figure}

We first compared the summaries on the gene--gene interaction (GGI) benchmark from Du et al.~\cite{du2019gene2vec}, restricting the analysis to the common set of 15,360 genes.
For each gene pair, we combined the corresponding gene summary embeddings by element-wise addition and used logistic regression to predict whether the paired genes interact.
Predictive performance was quantified using the area under the receiver operating characteristic curve (AUROC)~\cite{hanley1982meaning} across five-fold cross-validation.
Across all three embedding models, GeneScholar summaries yielded higher mean AUROCs than those from both curated database (Fig.~\ref{fig:interaction_prediction}a).

We next compared the summaries on two protein--protein interaction (PPI) benchmarks, Lit-BM and HuRI.
Lit-BM comprises binary interactions supported by multiple traceable literature reports~\cite{rolland2014proteome}, whereas HuRI comprises interactions identified through systematic screening using multiple PPI assays~\cite{luck2020reference}.
Using the same strategy as for the GGI benchmark, we found that GeneScholar summaries consistently achieved the best performance across all three embedding models on both benchmarks (Fig.~\ref{fig:interaction_prediction}b,c).
Notably, GeneScholar's performance advantage was more pronounced on Lit-BM than on HuRI, consistent with its literature-based design.
Finally, we compared the summaries on the heart tissue-specific functional interaction network developed by Greene et al.~\cite{greene2015understanding}, on which GeneScholar summaries again achieved the best performance (Fig.~\ref{fig:interaction_prediction}d). ROC curves and detailed numerical results for all interaction-prediction benchmarks are provided in Supplementary Fig.~S2 and Supplementary Table~S6, respectively.

\subsubsection{GeneScholar summaries are effective in cell-type and patient phenotype identification}
At the cellular level, we integrated gene representations based on summaries with single-cell expression profiles from two datasets.
We evaluated cell-type clustering and annotation on both the PBMC 10k~\cite{cao2022multi} and Aorta~\cite{li2020single} datasets, as well as ascending thoracic aortic aneurysm phenotype clustering and classification on Aorta.

\begin{figure}[htbp]
    \centering
    \includegraphics[width=\textwidth]{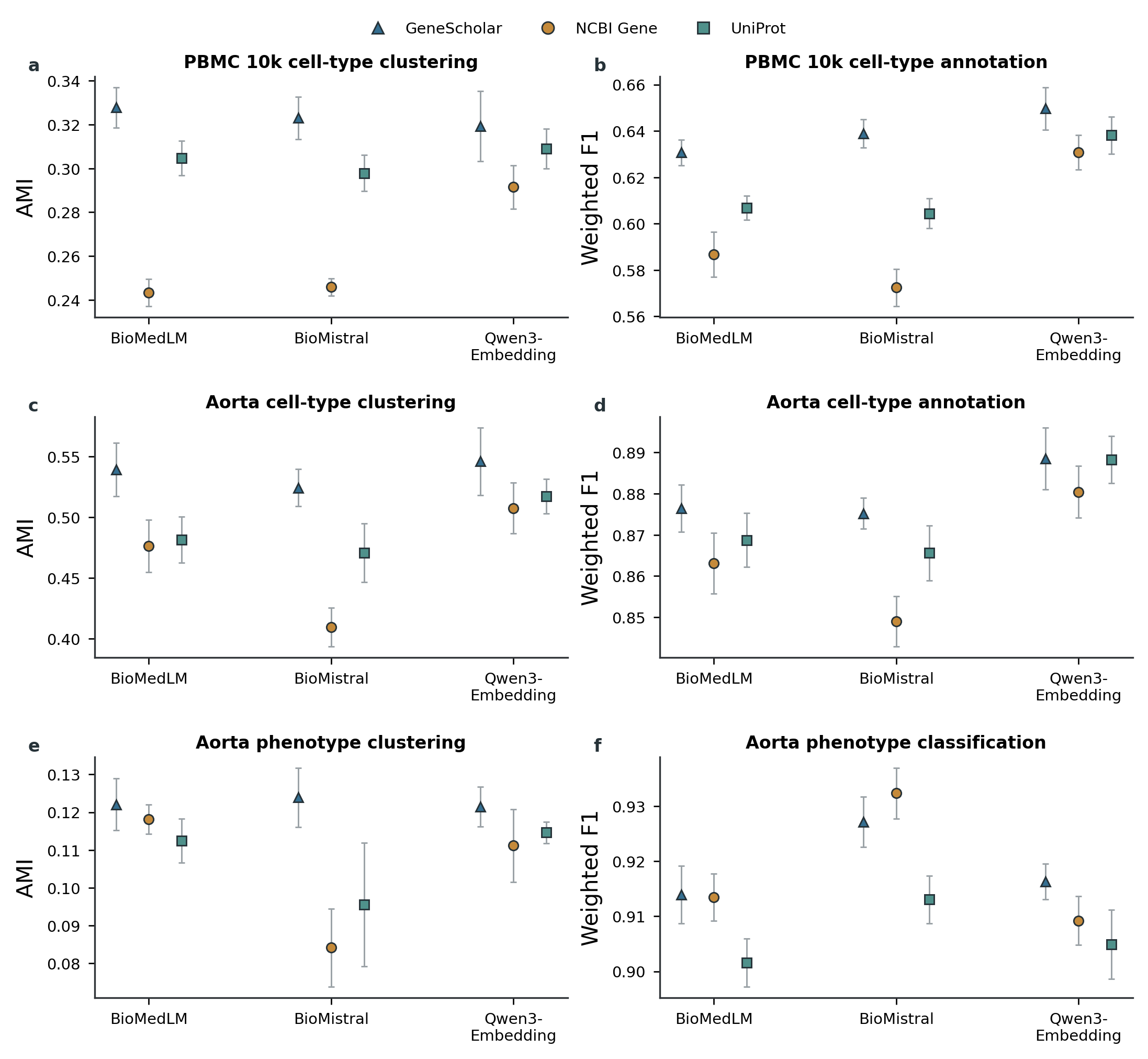}
    \caption{\textbf{GeneScholar summaries generally perform best across cell-level tasks in two single-cell datasets.}
    \textbf{a,b}, Performance in cell-type clustering and annotation on PBMC 10k, respectively. \textbf{c--f}, Performance in cell-type clustering, cell-type annotation, phenotype clustering, and phenotype classification on the Aorta dataset, respectively. Points and error bars show the mean $\pm$ s.d. of the performance metric across ten repeated evaluations. Blue triangles, ochre circles, and teal squares denote results based on GeneScholar, NCBI Gene, and UniProt summaries, respectively. Y-axis ranges differ among panels.}
    \label{fig:single_cell_analysis}
\end{figure}

On the PBMC 10k dataset, GeneScholar summaries achieved the best performance in both cell-type clustering and annotation across all the three embedding models, as measured by mean adjusted mutual information (AMI)~\cite{vinh2009information} and mean weighted $F_1$ scores~\cite{van1979information}, respectively (Fig.~\ref{fig:single_cell_analysis}a,b).
On the Aorta dataset, GeneScholar summaries achieved the best performance in 11 of the 12 model--task combinations, but ranked second for phenotype classification with BioMistral --- yielding a mean weighted $F_1$ score only 0.005 below that of NCBI Gene summaries (Fig.~\ref{fig:single_cell_analysis}c--f).
Detailed numerical results for all single-cell analysis are provided in Supplementary Table~S7.

\subsubsection{GeneScholar summaries are effective in patient survival prediction}

At the patient level, we compared the summaries on overall survival prediction across four cancer cohorts: TCGA-BLCA~\cite{robertson2017comprehensive}, TCGA-BRCA~\cite{cancer2012comprehensive}, and TCGA-GBMLGG~\cite{ceccarelli2016molecular} from The Cancer Genome Atlas (TCGA)~\cite{weinstein2013cancer}, and the Chinese Glioma Genome Atlas (CGGA) cohort~\cite{zhao2021chinese}.
We used the same expression-weighted averaging strategy as in the single-cell analysis to construct patient representations from gene representations based on summaries and bulk expression profiles, and then fitted Cox proportional hazards models to predict survival.
Predictive performance was quantified on held-out patients using the concordance index (C-index)~\cite{harrell1996multivariable} across repeated train--test splits.

\begin{figure}[htbp]
    \centering
    \includegraphics[width=\textwidth]{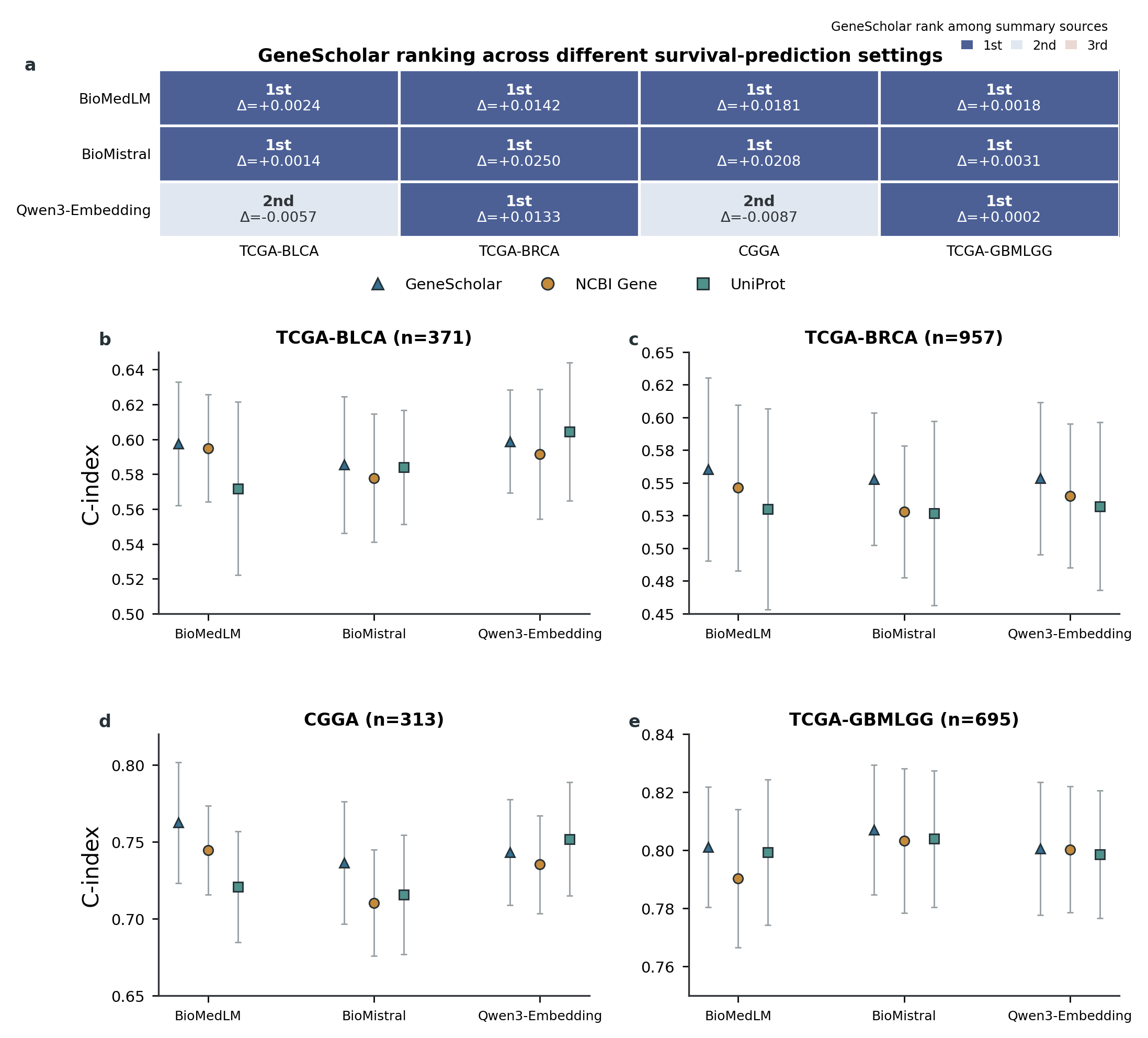}
    \caption{\textbf{GeneScholar summaries achieve the highest survival-prediction performance in most evaluations across four patient cohorts.}
    \textbf{a}, GeneScholar's rank among the three summary sources across survival-prediction evaluations. Box colours indicate GeneScholar's rank in each evaluation; $\Delta$ is calculated as the GeneScholar C-index minus the highest C-index among the two curated databases. \textbf{b--e}, Overall survival-prediction performance in TCGA-BLCA (\textbf{b}), TCGA-BRCA (\textbf{c}), CGGA (\textbf{d}), and TCGA-GBMLGG (\textbf{e}). Points and error bars show the mean $\pm$ s.d. of the C-index across ten repeated experiments. Blue triangles, ochre circles, and teal squares denote results based on GeneScholar, NCBI Gene, and UniProt summaries, respectively. Y-axis ranges differ among panels.}
    \label{fig:survival_prediction}
\end{figure}

GeneScholar summaries achieved the best performance in 10 of the 12 evaluations across the four cohorts and three embedding models (Fig.~\ref{fig:survival_prediction}).
The two exceptions were TCGA-BLCA and CGGA with Qwen3-Embedding, in which UniProt outperformed GeneScholar by less than 0.01 in mean test C-index.
Despite differences in predictive performance across cohorts, GeneScholar summaries retained their advantage in most evaluation settings.
Detailed results for all survival analyses are given in Supplementary Table~S8.

Across diverse downstream biological tasks spanning molecular interaction prediction, single-cell analysis, and patient survival prediction, GeneScholar summaries generally outperformed those from NCBI Gene and UniProt under all three embedding models.
Together with GeneScholar's advantage in summary quality, this stronger performance in downstream biological analyses demonstrates its effectiveness as an automated tool for gene research.

\section{Discussion}
In this study, we present GeneScholar, an effective and efficient LLM-driven automated tool that generates traceable gene summaries by aggregating broad gene knowledge from the biomedical literature to support diverse downstream biomedical research tasks.
Unlike existing approaches that rely on fine-tuned models or lack traceability to their underlying knowledge sources, GeneScholar integrates gene-specific literature collection and multi-view literature selection with an LLM-based synthesis architecture, enabling flexible adaptation to new backbone models and continual incorporation of new research findings without model retraining.
With this design, GeneScholar generated compact summaries for 19,323 human genes, creating a large-scale resource with explicit links to source publications.
Compared with NCBI Gene and UniProt, GeneScholar showed a clear advantage in efficiency and summary quality, and its generally higher performance across diverse downstream tasks and datasets further indicates its outstanding effectiveness and broad applicability in biomedical research.

Despite its pronounced ability as a tool for biomedical research, GeneScholar remains limited in the depth of knowledge synthesis, particularly for extensively studied genes, because full texts cannot be consistently accessed at scale and practical costs limit the amount of literature used per gene.
These challenges call for a more flexible and autonomous system that can iteratively explore the literature, adapt its search to specific questions, and derive evidence-based conclusions through an interpretable process.
In addition to characterizing individual genes, examining cross-gene relationships --- such as shared Gene Ontology annotations, pathway membership, and functional associations --- offers a broader opportunity for biological analysis and knowledge synthesis.
More broadly, expanding such synthesis beyond genes to diseases, drugs, and other biomedical entities represents another important direction for future research.
Ultimately, our long-term goal is to evolve GeneScholar from a gene-summary tool into a virtual researcher for biological discovery.

\section*{Methods}

Given a target gene, GeneScholar generates a corresponding evidence-linked summary through a three-phase pipeline including \textit{gene-specific literature collection}, \textit{multi-view literature selection}, and \textit{LLM-based synthesis}~(Fig.~1). The effectiveness and efficiency of GeneScholar had been extensively evaluated against expert-curated gene-summary resources across diverse downstream biomedical research tasks.  The following sections detail the techniques used to implement GeneScholar, and the tasks and strategies employed in the evaluations.

\subsection*{Gene-specific literature collection}
Given a gene name as input, GeneScholar first retrieves the corresponding gene metadata, including the NCBI Gene identifier, official symbol, full name, and aliases, from MyGene.info~\cite{xin2016high}. 
This NCBI Gene identifier is then used to collect the publications associated with the gene from the NCBI Gene database, forming the \textit{initial publication corpus}, in which each publication is identified by a PubMed identifier (PMID).
For each publication, GeneScholar then extracts its content, which currently consists of the title and abstract (future updated version was considered to contain the full publication content), along with the publication year and journal, from the corresponding PubMed record~\cite{lu2011pubmed}.
GeneScholar further obtains the journal ranking and SCImago Journal Rank (SJR) score~\cite{gonzalez2010new} from SCImago, as well as the journal \textit{h}-index and citation information from OpenAlex~\cite{priem2022openalex}.
Together, these steps compile gene metadata, publication content, and bibliometric information to support subsequent literature selection and knowledge synthesis.

\subsection*{Multi-view literature selection}
Publications in the \textit{initial publication corpus} are not always relevant to the target gene. 
GeneScholar therefore uses PubTator 3.0~\cite{wei2024pubtator}, a biomedical entity recognition and normalization tool, to filter out irrelevant publications.
In this filtering step, GeneScholar first excludes publications whose abstracts contain fewer than 10 characters and then applies PubTator 3.0 to the content of each remaining publication.
Publications in which the target gene is not detected are discarded, and the retained publications form the \textit{refined publication corpus} for the target gene. To reduce computational cost, 
GeneScholar limits the number of input publications per gene for the \textit{LLM-based synthesis}. To this end, GeneScholar selects publications from the refined corpus by computing publication weights as multi-view scores that combine gene--publication relevance, journal influence, citation impact, and publication recency.
The source literature for summary generation is finally selected by applying personalized PageRank to the citation network constructed with the refined publication corpus. Here, the normalized weights serve as the personalization vector.

\paragraph*{Gene--publication relevance.}
To quantify gene--publication relevance, we first count occurrences of the target gene in each publication's content. 
However, because publications differ in content length, raw occurrence counts are unsuitable for direct comparison across publications. 
Following previous studies~\cite{li2011fast,erenel2012nonlinear}, we therefore adapt a scoring strategy that normalizes target-gene occurrence counts by content length under logarithmic transformation.
As the target gene is likely to be a central focus of publications that mention it in the title, we further increase the relevance score for such publications.

Specifically, for a publication \(i\) in the refined publication corpus of the target gene, let \(H_i\) denote the number of target-gene occurrences in its content, \(W_i\) denote the length of its content in words, and \(B_i\) denote a binary variable that indicates whether or not the target gene is mentioned in the title. $B_i$=1 if yes, otherwise 0. 
The gene--publication relevance score \(R_i\) is then defined as
\begin{equation}
R_i
=
B_i
+
\frac{\log(1+\alpha H_i)}
{\log(1+\alpha W_i)},
\end{equation}
where \(\alpha\) is a fixed smoothing parameter. We randomly select 10,000 genes, collect all \(N\) publications from their refined publication corpora, and compute \(\alpha\) as
\begin{equation}
\alpha
=
\frac{1}{q_3}
\frac{L_{\mathrm{ref}}}{\bar{L}},
\end{equation}
where \(\bar{L}\) and \(L_{\mathrm{ref}}\) denote the median and mean of \(W_1,\ldots,W_N\), respectively, and \(q_3\) denotes the third quartile of \(H_1,\ldots,H_N\).

\paragraph*{Journal influence.}
Journal influence reflects the academic standing of the journal in which a publication appears. As publications in higher-impact journals tend to be methodologically more solid and contain more reliable results~\cite{fleming2014systematic,heidenreich2023study}, this standing can indicate the credibility and importance of the knowledge that a publication reports.
To quantify journal influence, we combine three metrics: journal ranking, which reflects a journal's highest quartile across its subject categories; the SJR score, which captures citation impact weighted by the prestige of citing journals; and the journal \textit{h}-index~\cite{hirsch2005index}, which summarizes cumulative citation impact.

Specifically, we define the journal ranking score \(Q_i\) as 1.00, 0.75, 0.50, or 0.25 for Q1--Q4 journals, and as 0 when no quartile is available.
To prevent extreme values from dominating the journal influence score, we apply logarithmic normalization to the journal's SJR score \(S_i\) and \textit{h}-index \(h_i\):
\begin{equation}
\operatorname{NormLog}(x;x_{\max})
=
\frac{\log(1+x)}
{\log(1+x_{\max})},
\end{equation}
where \(x\) denotes \(S_i\) or \(h_i\), and \(x_{\max}\) denotes the corresponding maximum \(S_{\max}\) or \(h_{\max}\) across all journals.
The journal influence score \(J_i\) is then computed as a weighted sum of these three components:
\begin{equation}
J_i
=
0.5Q_i
+
0.3\,\operatorname{NormLog}
\left(S_i;S_{\max}\right)
+
0.2\,\operatorname{NormLog}
\left(h_i;h_{\max}\right).
\end{equation}
Journal ranking receives the largest weight as a robust measure of journal standing, and the SJR score receives the second-largest weight because it adds continuous resolution among journals assigned the same ranking. The journal \textit{h}-index accumulates over a journal's lifetime and grows with publication volume rather than reflecting current standing alone, and therefore receives the smallest weight.

\paragraph*{Citation impact.}
Citation impact reflects the number of citations received by a publication. Specifically, let \(V_g\) denote the refined publication corpus for the target gene \(g\). For each publication \(i \in V_g\), we compute the citation impact score \(C_i\) by applying logarithmic normalization to its citation count \(c_i\):
\begin{equation}
C_i
=
\operatorname{NormLog}\left(
c_i;
\max_{k\in V_g}c_k
\right).
\end{equation}

\paragraph*{Publication recency.}
Publication recency reflects the temporal proximity of a publication to the time of analysis.
Specifically, for a publication \(i\), let \(y_i\) denote its publication year and \(y_a\) denote the analysis year. The publication recency score \(T_i\) is then defined as
\begin{equation}
T_i
=
0.3
+
0.7\exp[-\lambda\max(y_a-y_i,0)],
\end{equation}
where \(\lambda\) denotes the decay rate and is set to 0.1 per year. 
The fixed floor of 0.3 helps prevent older publications of enduring value from being overlooked, whereas the exponential term weighted by 0.7 ensures that \(T_i\) decreases smoothly as publication age increases.

\paragraph*{Citation network construction and personalized PageRank.}
For each target gene \(g\), we construct a directed citation network (or graph) \(G_g=(V_g,E_g)\), where \(V_g\) denotes the refined publication corpus for \(g\), and \(E_g\) contains a directed edge \((i,j)\) for \(i,j\in V_g\) when publication \(i\) cites publication \(j\).

The weight \(v_i\) of each publication \(i\in V_g\) is computed by combining the gene--publication relevance score \(R_i\), the journal influence score \(J_i\), the citation impact score \(C_i\), and the publication recency score \(T_i\):
\begin{equation}
v_i
=
(R_i+0.5\,J_i+0.5\,C_i)T_i.
\end{equation}
As both journal influence and citation impact are bibliometric signals, each of which receives a weight of 0.5, and they together carry the same weight as gene--publication relevance. Publication recency then scales this weighted sum to incorporate more recent findings and help offset the citation disadvantage of newer publications.

We then normalize the publication weights over \(V_g\) to form the personalization vector and compute personalized PageRank on \(G_g\). For each publication \(i\in V_g\), the normalized personalization weight \(\tilde{v}_i\) and personalized PageRank score \(\pi_i\) are evaluated by
\begin{equation}
\begin{aligned}
\tilde{v}_i
&=
\frac{v_i}{\sum_{k\in V_g}v_k},
\\
\pi_i
&=
d\left[
\sum_{\substack{j\in V_g\\(j,i)\in E_g}}
\frac{\pi_j}{\deg^{+}_{G_g}(j)}
+
\tilde{v}_i
\sum_{\substack{j\in V_g\\\deg^{+}_{G_g}(j)=0}}
\pi_j
\right]
+
(1-d)\tilde{v}_i,
\end{aligned}
\end{equation}
where \(\deg^{+}_{G_g}(j)\) denotes the number of outgoing citation edges from publication \(j\) in \(G_g\), and \(d\) denotes the damping factor, which is set to 0.85 following the default setting in NetworkX~\cite{hagberg2007exploring}.
Finally, we rank the publications in \(V_g\) in descending order of \(\pi_i\) and select a specified number of top-ranked publications (top-10 in this paper) as the source literature for the \textit{LLM-based synthesis} phase.

\subsection*{LLM-based synthesis}

GeneScholar synthesizes the selected publications into a gene summary with explicit sentence-level links to the supporting literature. This synthesis phase consists of three sequential modules: an extractor, a verifier, and an aggregator, which run as separate instances of the general-purpose LLM DeepSeek-R1-0528. Each module is defined by a dedicated prompt without task-specific fine-tuning, and no context is shared across the three instances.

From the content of each selected publication, the extractor produces candidate atomic claims for the target gene. Each candidate claim is paired with its source sentences and is required to express a single fact that explicitly mentions the target gene by its official symbol, full name, or alias. All source sentences are checked to ensure that they appear in the corresponding publication's content.
The verifier evaluates each candidate claim individually, given only the claim, the target gene's metadata, and the source publication's content. A candidate claim is retained as a verified claim only if it explicitly refers to the target gene and is directly supported by the source publication's content without external knowledge or additional inference.
All verified claims for the target gene are then provided together to the aggregator as the sole information source for summary generation. The aggregator generates summary sentences by synthesizing findings across these claims, and each sentence is required to be directly supported by its underlying claims and explicitly mapped to them. The resulting sentences are concatenated to form the final gene summary, in which each sentence is linked through its supporting claims and their source sentences to the corresponding source publications.

\subsection*{Information coverage and computational cost}
To evaluate the trade-off between information coverage and computational cost, we randomly selected 100 genes, each with at least 50 publications in its refined publication corpus.
For each gene, we generated summaries using the top \(M\) publications in terms of the personalized PageRank ranking score, for \(M \in \{1, 5, 10, 20, 30, 40, 50\}\).

Information coverage was assessed using the verified claims obtained before aggregation.
For a gene \(g\), let \(\mathcal{K}_{g,M}\) denote the set of verified claims obtained from the top \(M\) publications.
Each verified claim \(c\) was encoded into a vector \(\mathbf{u}_c\) using the text-embedding model Qwen3-Embedding-8B~\cite{zhang2025qwen3}.
Taking \(\mathcal{K}_{g,50}\) as the reference set, we defined the mean maximum cosine similarity \(\mu_g(M)\) as
\begin{equation}
\mu_g(M)
=
\frac{1}{|\mathcal{K}_{g,50}|}
\sum_{c \in \mathcal{K}_{g,50}}
\max_{c' \in \mathcal{K}_{g,M}}
\cos(\mathbf{u}_c, \mathbf{u}_{c'}),
\end{equation}
where \(|\mathcal{K}_{g,50}|\) denotes the number of verified claims in \(\mathcal{K}_{g,50}\), and \(\cos(\mathbf{u}_c, \mathbf{u}_{c'})\) denotes the cosine similarity between \(\mathbf{u}_c\) and \(\mathbf{u}_{c'}\).
We then converted \(\mu_g(M)\) into the information coverage score \(I_g(M)\):
\begin{equation}
I_g(M)=\frac{\mu_g(M)-b}{1-b},
\end{equation}
where \(b\) is set to 0.5, which was approximately the mean cosine similarity observed between unrelated claims about the same target gene.
For each \(M\), we reported \(I_g(M)\) averaged across the 100 genes.

Computational cost is quantified by token usage and generation time across all three synthesis modules.
Token usage is defined as the sum of input and output tokens, where the output token count includes reasoning tokens.
Generation time is measured as the end-to-end runtime of LLM-based synthesis.
For each \(M\), let \(\bar{m}(M)\) denote the mean token usage or mean generation time across the 100 genes.
We report the normalized cost \(\bar{m}(M)/\bar{m}(50)\), which represents the mean cost at each \(M\) as a proportion of the mean cost at \(M=50\).

\subsection*{Rubric-based LLM evaluation}

To compare the quality of summaries generated by GeneScholar and expert-curated summaries from NCBI Gene and UniProt, we used a source-blinded, rubric-based LLM evaluation framework that does not rely on a gold-standard reference.
Under a common rubric, summaries were evaluated across five dimensions (or metrics): Coverage, Granularity, Structure, Contextualization, and Actionability, whose definitions and scoring criteria are given in Supplementary Table~S4.
Each dimension was scored on an integer scale from 1 to 10, and a summary's Overall score was defined as the arithmetic mean of its scores on the five dimensions.
Three LLMs from different model families served as evaluators: DeepSeek-R1-0528~\cite{guo2025deepseek}, GLM-5.1~\cite{zeng2026glm}, and Kimi-K2.6~\cite{moonshot2026kimik26}.
For each gene, the corresponding summaries were presented together to each evaluator anonymously and in randomized order.
When an expert-curated summary from NCBI Gene or UniProt was missing, we used the gene symbol as a placeholder.
Each gene was assessed independently by each evaluator, and no context was shared across genes or evaluators.
For each summary, we averaged the score on each dimension and the Overall score over the three evaluators for quality comparisons.
 
As summary length varies across GeneScholar, NCBI Gene, and UniProt and may influence evaluation scores, we further stratified the quality comparisons by relative summary length.
Specifically, for a gene \(g\) and database \(d\in\{\mathrm{NCBI\ Gene},\mathrm{UniProt}\}\), we defined the relative summary length \(r_{g,d}\) as
\begin{equation}
r_{g,d}=\frac{L_g^{\mathrm{GS}}}{L_g^d},
\end{equation}
where \(L_g^{\mathrm{GS}}\) and \(L_g^d\) denote the summary word counts for GeneScholar and database \(d\), respectively.
We then assigned each \(r_{g,d}\) to one of seven groups \(\mathcal{G}_k\) for \(k\in\{-2,-1,\ldots,4\}\) according to
\begin{equation}
r_{g,d}\in\mathcal{G}_k
\quad\Longleftrightarrow\quad
\begin{cases}
0<r_{g,d}<2^{-3/2}, & k=-2,\\
2^{k-1/2}\leq r_{g,d}<2^{k+1/2}, & -1\leq k\leq 3,\\
r_{g,d}\geq 2^{7/2}, & k=4.
\end{cases}
\end{equation}
The group \(\mathcal{G}_k\) is labeled \(2^k\times\) in Fig.~\ref{fig:summary-comparison}f, where \(1\times\) corresponds to cases in which GeneScholar and database \(d\) have similar summary lengths.
Within each \(\mathcal{G}_k\), we averaged the Overall score differences between GeneScholar and database \(d\) separately for NCBI Gene and UniProt.
Detailed statistics for each group are given in Supplementary Table~S9.

\subsection*{Downstream tasks for evaluating GeneScholar generated summaries}
Building on GenePT~\cite{chen2025simple}, we generated gene representations from GeneScholar, NCBI Gene, and UniProt summaries to compare their effectiveness in diverse downstream biomedical tasks.
Specifically, summaries from each source were encoded using three models: BioMedLM-2.7B~\cite{bolton2024biomedlm}, BioMistral-7B~\cite{labrak2024biomistral}, and Qwen3-Embedding-8B~\cite{zhang2025qwen3}. For each model, the final-layer hidden state of the last sequence token was used directly as the gene-level representation (or embedding).
We then evaluated the resulting representations across three categories of downstream tasks: interaction prediction, single-cell analysis, and survival prediction.
To ensure fair comparison, we restricted all downstream evaluations to the common set of 15,360 genes and used the same experimental setup for the three sources within each task and encoding model.

\paragraph*{Gene interaction prediction.}
For interaction prediction, we evaluated the gene representations across four benchmarks.
The gene--gene interaction (GGI) benchmark introduced by Du et al.~\cite{du2019gene2vec} defines interactions based on shared Gene Ontology annotations.
Two benchmarks focus on binary protein--protein interactions: Lit-BM~\cite{rolland2014proteome} consists of interactions supported by at least two traceable literature reports, whereas HuRI~\cite{luck2020reference} comprises interactions identified through systematic screening with multiple assays.
Finally, we included the HumanBase heart network~\cite{greene2015understanding} to assess the prediction of tissue-specific functional interactions. Details of the four benchmarks are provided in Supplementary Table~S10.

Following GenePT~\cite{chen2025simple}, we computed the representation \(\mathbf{x}_{a,b}\) of each gene pair \((a,b)\) as the element-wise sum of the two gene representations:
\begin{equation}
\mathbf{x}_{a,b}
=
\mathbf{e}_a+\mathbf{e}_b,
\end{equation}
where \(\mathbf{e}_a\) and \(\mathbf{e}_b\) denote the representations of genes \(a\) and \(b\), respectively.
For each combination of benchmark, summary source, and encoding model, we trained an \(\ell_2\)-regularized logistic regression model on the gene-pair representations by minimizing the binary cross-entropy loss to classify gene pairs as interacting or non-interacting.
Predictive performance was quantified by the area under the receiver operating characteristic curve (AUROC)~\cite{hanley1982meaning}.

For GGI, positive and negative gene pairs were derived from the benchmark's existing interaction labels. For Lit-BM and HuRI, positive pairs were taken separately from the recorded interactions in each dataset, and negative pairs were randomly sampled after excluding interactions recorded in either dataset, because both benchmarks address protein--protein interaction prediction. For the HumanBase heart network, recorded interactions served as positive pairs, and negative pairs were randomly sampled.
All four benchmarks were evaluated using five-fold gene-partition cross-validation, in which no gene appeared simultaneously in both the training and test sets of any fold. We reported the mean and standard deviation of the AUROC across the five folds.

\paragraph*{Single-cell analysis.}
For single-cell analysis, we evaluated the gene representations on the PBMC 10k~\cite{cao2022multi} and Aorta~\cite{li2020single} datasets, whose details are provided in Supplementary Table~S11.
Following GenePT~\cite{chen2025simple}, we computed the representation \(\mathbf{E}_c\) of each cell \(c\) as the expression-weighted mean of the gene representations:
\begin{equation}
\mathbf{E}_c
=
\frac{\sum_g x_{cg}\mathbf{e}_g}
{\sum_g x_{cg}},
\end{equation}
where \(x_{cg}\) denotes the expression of gene \(g\) in cell \(c\) and \(\mathbf{e}_g\) denotes the summary-based representation of gene \(g\).
The PBMC 10k dataset includes cell-type labels, whereas the Aorta dataset includes both cell-type and patient phenotype labels.
Accordingly, we evaluated the cell representations across six tasks: cell-type clustering and annotation on both datasets, and phenotype clustering and classification on Aorta.
Performance was quantified by adjusted mutual information (AMI)~\cite{vinh2009information} for clustering and by the weighted \(F_1\) score for annotation and classification.
To obtain stable performance estimates, we repeated each task ten times with different random seeds and reported the mean and standard deviation of the resulting scores.

For cell-type and phenotype clustering, we applied \(k\)-means~\cite{macqueen1967some} directly to the cell representations and set the number of clusters to the number of cell types or phenotypes, respectively.
For cell-type annotation, we partitioned the cells into an 80\% reference set and a 20\% test set while maintaining similar label proportions in both sets.
We then predicted the cell-type label \(\hat{y}_c\) of each cell \(c\) in the test set by majority voting among its ten nearest reference cells:
\begin{equation}
\hat{y}_c
=
\arg\max_y
\sum_{t\in\mathcal{N}_{10}(c)}
\mathbf{1}(y_t=y),
\end{equation}
where \(\mathcal{N}_{10}(c)\) denotes the set of ten reference cells nearest to \(c\) by cosine distance between cell representations, \(y_t\) denotes the known cell-type label of reference cell \(t\), and \(\mathbf{1}(\cdot)\) denotes the indicator function.
For phenotype classification on Aorta, we followed the same partitioning strategy as in cell-type annotation and trained an \(\ell_2\)-regularized logistic regression model with balanced class weights on the standardized cell representations by minimizing the cross-entropy loss.

\paragraph*{Survival prediction.}
For survival prediction, we evaluated the gene representations across four cancer cohorts with bulk gene-expression profiles: TCGA-BLCA~\cite{robertson2017comprehensive}, TCGA-BRCA~\cite{cancer2012comprehensive}, and TCGA-GBMLGG~\cite{ceccarelli2016molecular} from The Cancer Genome Atlas (TCGA)~\cite{weinstein2013cancer}, along with one cohort from the Chinese Glioma Genome Atlas (CGGA)~\cite{zhao2021chinese}.
Details of these cohorts are provided in Supplementary Table~S12.

For each patient \(p\), we computed the patient representation \(\mathbf{E}_p\) by taking the expression-weighted mean of the gene representations, as in the single-cell analysis:
\begin{equation}
\mathbf{E}_p
=
\frac{\sum_g x_{pg}\mathbf{e}_g}
{\sum_g x_{pg}},
\end{equation}
where \(x_{pg}\) denotes the expression of gene \(g\) in patient \(p\) and \(\mathbf{e}_g\) denotes the summary-based representation of gene \(g\).
Each patient's survival outcome was defined by a survival time and an event indicator.
The survival time was measured from the start of observation to death or the last follow-up, and the event indicator was coded as 1 for death and 0 for right censoring.
To assess predictive performance within each cohort, we partitioned the patients into a 75\% training set and a 25\% test set across ten random splits.
In each split, we first reduced both the training and test patient representations to ten dimensions via principal component analysis (PCA)~\cite{pearson1901liii} fitted on the training set.
Using these reduced representations, we then trained an \(\ell_2\)-penalized Cox proportional hazards model~\cite{cox1972regression,verweij1994penalized} with a regularization parameter of 0.1 on the training set and evaluated the model on the test set.
Predictive performance was quantified by the concordance index (C-index)~\cite{harrell1996multivariable}.
We reported the mean and standard deviation of the test C-index across the ten splits.


\bibliographystyle{unsrt}  
\bibliography{references}

@article{maglott2005entrez,
  title={Entrez Gene: gene-centered information at NCBI},
  author={Maglott, Donna and Ostell, Jim and Pruitt, Kim D and Tatusova, Tatiana},
  journal={Nucleic acids research},
  volume={33},
  number={suppl\_1},
  pages={D54--D58},
  year={2005},
  publisher={Oxford University Press}
}

@article{brown2015gene,
  title={Gene: a gene-centered information resource at NCBI},
  author={Brown, Garth R and Hem, Vichet and Katz, Kenneth S and Ovetsky, Michael and Wallin, Craig and Ermolaeva, Olga and Tolstoy, Igor and Tatusova, Tatiana and Pruitt, Kim D and Maglott, Donna R and others},
  journal={Nucleic acids research},
  volume={43},
  number={D1},
  pages={D36--D42},
  year={2015},
  publisher={Oxford University Press}
}

@article{uniprot2018uniprot,
  title={UniProt: the universal protein knowledgebase},
  author={UniProt Consortium, The},
  journal={Nucleic acids research},
  volume={46},
  number={5},
  pages={2699--2699},
  year={2018},
  publisher={Oxford University Press}
}

@article{kishore2020automated,
  title={Automated generation of gene summaries at the Alliance of Genome Resources},
  author={Kishore, Ranjana and Arnaboldi, Valerio and Van Slyke, Ceri E and Chan, Juancarlos and Nash, Robert S and Urbano, Jose M and Dolan, Mary E and Engel, Stacia R and Shimoyama, Mary and Sternberg, Paul W and others},
  journal={Database},
  volume={2020},
  pages={baaa037},
  year={2020},
  publisher={Oxford University Press}
}

@article{kishore2024expanding,
  title={Expanding automated gene summaries for {Caenorhabditis} and parasitic nematode species in {WormBase}},
  author={Kishore, Ranjana and Arnaboldi, Valerio and Chen, Wen J. and Sternberg, Paul W.},
  journal={microPublication Biology},
  volume={2024},
  number={7},
  year={2024},
}

@inproceedings{chen2024genesum,
  title={Genesum: Large language model-based gene summary extraction},
  author={Chen, Zhijian and Hu, Chuan and Wu, Min and Long, Qingqing and Wang, Xuezhi and Zhou, Yuanchun and Xiao, Meng},
  booktitle={2024 IEEE International Conference on Bioinformatics and Biomedicine (BIBM)},
  pages={1438--1443},
  year={2024},
  organization={IEEE}
}

@article{dhanasekar2025genechat,
  title={{GeneChat}: A multi-modal large language model for gene function prediction},
  author={Dhanasekar, Shashi and Saranathan, Akash and Xie, Pengtao},
  journal={bioRxiv},
  year={2025}
}

@article{chen2007finding,
  title={Finding scientific gems with Google’s PageRank algorithm},
  author={Chen, Peng and Xie, Huafeng and Maslov, Sergei and Redner, Sidney},
  journal={Journal of informetrics},
  volume={1},
  number={1},
  pages={8--15},
  year={2007},
  publisher={Elsevier}
}

@article{bollen2009principal,
  title={A principal component analysis of 39 scientific impact measures},
  author={Bollen, Johan and Van de Sompel, Herbert and Hagberg, Aric and Chute, Ryan},
  journal={PloS one},
  volume={4},
  number={6},
  pages={e6022},
  year={2009},
  publisher={Public Library of Science San Francisco, USA}
}

@article{gonzalez2010new,
  title={A new approach to the metric of journals’ scientific prestige: The SJR indicator},
  author={Gonz{\'a}lez-Pereira, Borja and Guerrero-Bote, Vicente P and Moya-Aneg{\'o}n, F{\'e}lix},
  journal={Journal of informetrics},
  volume={4},
  number={3},
  pages={379--391},
  year={2010},
  publisher={Elsevier}
}

@article{brin1998anatomy,
  title={The anatomy of a large-scale hypertextual web search engine},
  author={Brin, Sergey and Page, Lawrence},
  journal={Computer networks and ISDN systems},
  volume={30},
  number={1-7},
  pages={107--117},
  year={1998},
  publisher={Elsevier}
}

@article{wei2024pubtator,
  title={PubTator 3.0: an AI-powered literature resource for unlocking biomedical knowledge},
  author={Wei, Chih-Hsuan and Allot, Alexis and Lai, Po-Ting and Leaman, Robert and Tian, Shubo and Luo, Ling and Jin, Qiao and Wang, Zhizheng and Chen, Qingyu and Lu, Zhiyong},
  journal={Nucleic Acids Research},
  volume={52},
  number={W1},
  pages={W540--W546},
  year={2024},
  publisher={Oxford University Press}
}

@inproceedings{liu2023g,
  title={G-eval: NLG evaluation using gpt-4 with better human alignment},
  author={Liu, Yang and Iter, Dan and Xu, Yichong and Wang, Shuohang and Xu, Ruochen and Zhu, Chenguang},
  booktitle={Proceedings of the 2023 conference on empirical methods in natural language processing},
  pages={2511--2522},
  year={2023}
}

@inproceedings{lee2024unisumeval,
  title={UniSumEval: Towards unified, fine-grained, multi-dimensional summarization evaluation for LLMs},
  author={Lee, Yuho and Yun, Taewon and Cai, Jason and Su, Hang and Song, Hwanjun},
  booktitle={Findings of the Association for Computational Linguistics: EMNLP 2024},
  pages={3941--3960},
  year={2024}
}

@inproceedings{hijazi2024using,
  title={Using large language models to evaluate biomedical query-focused summarisation},
  author={Hijazi, Hashem and Molla, Diego and Nguyen, Vincent and Karimi, Sarvnaz},
  booktitle={Proceedings of the 23rd Workshop on Biomedical Natural Language Processing},
  pages={236--242},
  year={2024}
}

@inproceedings{lin2004rouge,
  title={Rouge: A package for automatic evaluation of summaries},
  author={Lin, Chin-Yew},
  booktitle={Text summarization branches out},
  pages={74--81},
  year={2004}
}

@inproceedings{papineni2002bleu,
  title={Bleu: a method for automatic evaluation of machine translation},
  author={Papineni, Kishore and Roukos, Salim and Ward, Todd and Zhu, Wei-Jing},
  booktitle={Proceedings of the 40th annual meeting of the Association for Computational Linguistics},
  pages={311--318},
  year={2002}
}

@article{chen2025simple,
  title={Simple and effective embedding model for single-cell biology built from ChatGPT},
  author={Chen, Yiqun and Zou, James},
  journal={Nature biomedical engineering},
  volume={9},
  number={4},
  pages={483--493},
  year={2025},
  publisher={Nature Publishing Group UK London}
}

@inproceedings{labrak2024biomistral,
  title={Biomistral: A collection of open-source pretrained large language models for medical domains},
  author={Labrak, Yanis and Bazoge, Adrien and Morin, Emmanuel and Gourraud, Pierre-Antoine and Rouvier, Mickael and Dufour, Richard},
  booktitle={Findings of the association for computational linguistics: acl 2024},
  pages={5848--5864},
  year={2024}
}

@article{bolton2024biomedlm,
  title={Biomedlm: A 2.7 b parameter language model trained on biomedical text},
  author={Bolton, Elliot and Venigalla, Abhinav and Yasunaga, Michihiro and Hall, David and Xiong, Betty and Lee, Tony and Daneshjou, Roxana and Frankle, Jonathan and Liang, Percy and Carbin, Michael and others},
  journal={arXiv preprint arXiv:2403.18421},
  year={2024}
}

@article{zhang2025qwen3,
  title={Qwen3 embedding: Advancing text embedding and reranking through foundation models},
  author={Zhang, Yanzhao and Li, Mingxin and Long, Dingkun and Zhang, Xin and Lin, Huan and Yang, Baosong and Xie, Pengjun and Yang, An and Liu, Dayiheng and Lin, Junyang and others},
  journal={arXiv preprint arXiv:2506.05176},
  year={2025}
}

@article{rolland2014proteome,
  title={A proteome-scale map of the human interactome network},
  author={Rolland, Thomas and Ta{\c{s}}an, Murat and Charloteaux, Benoit and Pevzner, Samuel J and Zhong, Quan and Sahni, Nidhi and Yi, Song and Lemmens, Irma and Fontanillo, Celia and Mosca, Roberto and others},
  journal={Cell},
  volume={159},
  number={5},
  pages={1212--1226},
  year={2014},
  publisher={Elsevier}
}

@article{luck2020reference,
  title={A reference map of the human binary protein interactome},
  author={Luck, Katja and Kim, Dae-Kyum and Lambourne, Luke and Spirohn, Kerstin and Begg, Bridget E and Bian, Wenting and Brignall, Ruth and Cafarelli, Tiziana and Campos-Laborie, Francisco J and Charloteaux, Benoit and others},
  journal={Nature},
  volume={580},
  number={7803},
  pages={402--408},
  year={2020},
  publisher={Nature Publishing Group UK London}
}

@article{du2019gene2vec,
  title={Gene2vec: distributed representation of genes based on co-expression},
  author={Du, Jingcheng and Jia, Peilin and Dai, Yulin and Tao, Cui and Zhao, Zhongming and Zhi, Degui},
  journal={BMC genomics},
  volume={20},
  number={Suppl 1},
  pages={82},
  year={2019},
  publisher={Springer}
}

@article{li2020single,
  title={Single-cell transcriptome analysis reveals dynamic cell populations and differential gene expression patterns in control and aneurysmal human aortic tissue},
  author={Li, Yanming and Ren, Pingping and Dawson, Ashley and Vasquez, Hernan G and Ageedi, Waleed and Zhang, Chen and Luo, Wei and Chen, Rui and Li, Yumei and Kim, Sangbae and others},
  journal={Circulation},
  volume={142},
  number={14},
  pages={1374--1388},
  year={2020},
  publisher={Lippincott Williams \& Wilkins Hagerstown, MD}
}

@inproceedings{min2023factscore,
  title={FActScore: Fine-grained atomic evaluation of factual precision in long form text generation},
  author={Min, Sewon and Krishna, Kalpesh and Lyu, Xinxi and Lewis, Mike and Yih, Wen-tau and Koh, Pang and Iyyer, Mohit and Zettlemoyer, Luke and Hajishirzi, Hannaneh},
  booktitle={Proceedings of the 2023 conference on empirical methods in natural language processing},
  pages={12076--12100},
  year={2023}
}

@inproceedings{dhuliawala2024chain,
  title={Chain-of-verification reduces hallucination in large language models},
  author={Dhuliawala, Shehzaad and Komeili, Mojtaba and Xu, Jing and Raileanu, Roberta and Li, Xian and Celikyilmaz, Asli and Weston, Jason},
  booktitle={Findings of the association for computational linguistics: acl 2024},
  pages={3563--3578},
  year={2024}
}

@inproceedings{gao2023enabling,
  title={Enabling large language models to generate text with citations},
  author={Gao, Tianyu and Yen, Howard and Yu, Jiatong and Chen, Danqi},
  booktitle={Proceedings of the 2023 conference on empirical methods in natural language processing},
  pages={6465--6488},
  year={2023}
}

@article{seal2026genenames,
  author = {Seal, Ruth L and Braschi, Bryony and Gray, Kristian and McClay, James and Tweedie, Susan and Bruford, Elspeth A},
  title   = {Genenames.org: the HGNC and PGNC resources in 2026},
  journal = {Nucleic Acids Research},
  year    = {2026},
  volume  = {54},
  number  = {D1},
  pages   = {D1098--D1107},
  doi     = {10.1093/nar/gkaf1229}
}

@article{weinstein2013cancer,
  title={The cancer genome atlas pan-cancer analysis project},
  author={Weinstein, John N and Collisson, Eric A and Mills, Gordon B and Shaw, Kenna R and Ozenberger, Brad A and Ellrott, Kyle and Shmulevich, Ilya and Sander, Chris and Stuart, Joshua M},
  journal={Nature genetics},
  volume={45},
  number={10},
  pages={1113--1120},
  year={2013},
  publisher={Nature Publishing Group}
}

@article{zhao2021chinese,
  title={Chinese Glioma Genome Atlas (CGGA): a comprehensive resource with functional genomic data from Chinese glioma patients},
  author={Zhao, Zheng and Zhang, Ke-Nan and Wang, Qiangwei and Li, Guanzhang and Zeng, Fan and Zhang, Ying and Wu, Fan and Chai, Ruichao and Wang, Zheng and Zhang, Chuanbao and others},
  journal={Genomics, proteomics \& bioinformatics},
  volume={19},
  number={1},
  pages={1--12},
  year={2021},
  publisher={Oxford University Press}
}

@article{li2011fast,
  title={Fast text categorization using concise semantic analysis},
  author={Li, Zhixing and Xiong, Zhongyang and Zhang, Yufang and Liu, Chunyong and Li, Kuan},
  journal={Pattern Recognition Letters},
  volume={32},
  number={3},
  pages={441--448},
  year={2011},
  publisher={Elsevier}
}

@article{erenel2012nonlinear,
  title={Nonlinear transformation of term frequencies for term weighting in text categorization},
  author={Erenel, Zafer and Alt{\i}n{\c{c}}ay, Hakan},
  journal={Engineering Applications of Artificial Intelligence},
  volume={25},
  number={7},
  pages={1505--1514},
  year={2012},
  publisher={Elsevier}
}

@article{priem2022openalex,
  title={OpenAlex: A fully-open index of scholarly works, authors, venues, institutions, and concepts},
  author={Priem, Jason and Piwowar, Heather and Orr, Richard},
  journal={arXiv preprint arXiv:2205.01833},
  year={2022}
}

@article{hagberg2007exploring,
author={Hagberg, Aric and Swart, Pieter J and Schult, Daniel A},
title={Exploring network structure, dynamics, and function using NetworkX},
journal="Proceedings of the Python in Science Conference",
ISSN="2575-9752",
year="2008",
month="06",
pages="11-15"}

@article{xin2016high,
  title={High-performance web services for querying gene and variant annotation},
  author={Xin, Jiwen and Mark, Adam and Afrasiabi, Cyrus and Tsueng, Ginger and Juchler, Moritz and Gopal, Nikhil and Stupp, Gregory S and Putman, Timothy E and Ainscough, Benjamin J and Griffith, Obi L and others},
  journal={Genome biology},
  volume={17},
  number={1},
  pages={91},
  year={2016},
  publisher={Springer}
}

@article{howe2008future,
  title={The future of biocuration},
  author={Howe, Doug and Costanzo, Maria and Fey, Petra and Gojobori, Takashi and Hannick, Linda and Hide, Winston and Hill, David P and Kania, Renate and Schaeffer, Mary and St Pierre, Susan and others},
  journal={Nature},
  volume={455},
  number={7209},
  pages={47--50},
  year={2008},
  publisher={Nature Publishing Group UK London}
}

@article{wood2026empowering,
  title={Empowering biological knowledgebases: advances in human-in-the-loop AI-driven literature curation},
  author={Wood, Valerie and Jeffryes, Matt and Green, Andrew F and Blum, Matthias and Orchard, Sandra and Panni, Simona and Quaglia, Federica and Rodriguez-Esteban, Raul and Seager, James and Tosatto, Silvio CE and others},
  journal={Bioinformatics Advances},
  volume={6},
  number={1},
  pages={vbag028},
  year={2026},
  publisher={Oxford University Press}
}

@article{gobeill2020sib,
  title={SIB Literature Services: RESTful customizable search engines in biomedical literature, enriched with automatically mapped biomedical concepts},
  author={Gobeill, Julien and Caucheteur, D{\'e}borah and Michel, Pierre-Andr{\'e} and Mottin, Luc and Pasche, Emilie and Ruch, Patrick},
  journal={Nucleic acids research},
  volume={48},
  number={W1},
  pages={W12--W16},
  year={2020},
  publisher={Oxford University Press}
}

@article{wei2013pubtator,
  title={PubTator: a web-based text mining tool for assisting biocuration},
  author={Wei, Chih-Hsuan and Kao, Hung-Yu and Lu, Zhiyong},
  journal={Nucleic acids research},
  volume={41},
  number={W1},
  pages={W518--W522},
  year={2013},
  publisher={Oxford University Press}
}

@article{gene2026gene,
  title={The Gene Ontology knowledgebase in 2026},
  author={{The Gene Ontology Consortium}},
  journal={Nucleic Acids Research},
  volume={54},
  number={D1},
  pages={D1779--D1792},
  year={2026},
  publisher={Oxford University Press}
}

@article{lu2011pubmed,
  title={PubMed and beyond: a survey of web tools for searching biomedical literature},
  author={Lu, Zhiyong},
  journal={Database},
  volume={2011},
  pages={baq036},
  year={2011},
  publisher={Oxford University Press}
}

@article{arnaboldi2026ai,
  title={AI in biocuration: challenges, opportunities, and a roadmap for sustainable integration},
  author={Arnaboldi, Valerio and Schriml, Lynn M and Jeffryes, Matt and Li, Pengyuan and Bello, Susan and Sternberg, Paul and Bult, Carol and Cook, Charles E},
  journal={Bioinformatics Advances},
  volume={6},
  number={1},
  pages={vbag102},
  year={2026},
  publisher={Oxford University Press}
}

@article{hirschman2012text,
  title={Text mining for the biocuration workflow},
  author={Hirschman, Lynette and Burns, Gully AP and Krallinger, Martin and Arighi, Cecilia and Cohen, K Bretonnel and Valencia, Alfonso and Wu, Cathy H and Chatr-Aryamontri, Andrew and Dowell, Karen G and Huala, Eva and others},
  journal={Database},
  volume={2012},
  year={2012},
  publisher={Oxford Academic}
}

@article{holinski2020biocuration,
  title={Biocuration-mapping resources and needs},
  author={Holinski, Alexandra and Burke, Melissa L and Morgan, Sarah L and McQuilton, Peter and Palagi, Patricia M},
  journal={F1000Research},
  volume={9},
  pages={ELIXIR--1094},
  year={2020}
}

@article{lee2018scaling,
  title={Scaling up data curation using deep learning: an application to literature triage in genomic variation resources},
  author={Lee, Kyubum and Famiglietti, Maria Livia and McMahon, Aoife and Wei, Chih-Hsuan and MacArthur, Jacqueline Ann Langdon and Poux, Sylvain and Breuza, Lionel and Bridge, Alan and Cunningham, Fiona and Xenarios, Ioannis and others},
  journal={PLoS computational biology},
  volume={14},
  number={8},
  pages={e1006390},
  year={2018},
  publisher={Public Library of Science San Francisco, CA USA}
}

@article{tsherniak2017defining,
  title={Defining a cancer dependency map},
  author={Tsherniak, Aviad and Vazquez, Francisca and Montgomery, Phil G and Weir, Barbara A and Kryukov, Gregory and Cowley, Glenn S and Gill, Stanley and Harrington, William F and Pantel, Sasha and Krill-Burger, John M and others},
  journal={Cell},
  volume={170},
  number={3},
  pages={564--576},
  year={2017},
  publisher={Elsevier}
}

@article{ling2007generating,
  title={Generating gene summaries from biomedical literature: A study of semi-structured summarization},
  author={Ling, Xu and Jiang, Jing and He, Xin and Mei, Qiaozhu and Zhai, Chengxiang and Schatz, Bruce},
  journal={Information Processing \& Management},
  volume={43},
  number={6},
  pages={1777--1791},
  year={2007},
  publisher={Elsevier}
}

@inproceedings{jin2009towards,
  title={Towards automatic generation of gene summary},
  author={Jin, Feng and Huang, Minlie and Lu, Zhiyong and Zhu, Xiaoyan},
  booktitle={Proceedings of the BioNLP 2009 Workshop},
  pages={97--105},
  year={2009}
}

@article{ashburner2000gene,
  title={Gene ontology: tool for the unification of biology},
  author={Ashburner, Michael and Ball, Catherine A and Blake, Judith A and Botstein, David and Butler, Heather and Cherry, J Michael and Davis, Allan P and Dolinski, Kara and Dwight, Selina S and Eppig, Janan T and others},
  journal={Nature genetics},
  volume={25},
  number={1},
  pages={25--29},
  year={2000},
  publisher={Nature Publishing Group}
}

@article{schriml2022human,
  title={The human disease ontology 2022 update},
  author={Schriml, Lynn M and Munro, James B and Schor, Mike and Olley, Dustin and McCracken, Carrie and Felix, Victor and Baron, J Allen and Jackson, Rebecca and Bello, Susan M and Bearer, Cynthia and others},
  journal={Nucleic acids research},
  volume={50},
  number={D1},
  pages={D1255--D1261},
  year={2022},
  publisher={Oxford University Press}
}

@article{islamaj2025assessing,
  title={Assessing artificial intelligence (AI) implementation for assisting gene linking (at the National Library of Medicine)},
  author={Islamaj, Rezarta and Wei, Chih-Hsuan and Lai, Po-Ting and Huston, Melanie and Coss, Cathleen and Kochar, Preeti Gokal and Miliaras, Nicholas and Mork, James G and Rodionov, Oleg and Sekiya, Keiko and others},
  journal={JAMIA open},
  volume={8},
  number={1},
  pages={ooae129},
  year={2025},
  publisher={Oxford University Press}
}

@article{sternberg2024wormbase,
  title={WormBase 2024: status and transitioning to Alliance infrastructure},
  author={Sternberg, Paul W and Van Auken, Kimberly and Wang, Qinghua and Wright, Adam and Yook, Karen and Zarowiecki, Magdalena and Arnaboldi, Valerio and Becerra, Andr{\'e}s and Brown, Stephanie and Cain, Scott and others},
  journal={Genetics},
  volume={227},
  number={1},
  pages={iyae050},
  year={2024},
  publisher={Oxford University Press, US}
}

@article{antonazzo2020building,
  title={Building a pipeline to solicit expert knowledge from the community to aid gene summary curation},
  author={Antonazzo, Giulia and Urbano, Jose M and Marygold, Steven J and Millburn, Gillian H and Brown, Nicholas H},
  journal={Database},
  volume={2020},
  pages={baz152},
  year={2020},
  publisher={Oxford University Press}
}

@inproceedings{nenkova2004evaluating,
  title={Evaluating content selection in summarization: The pyramid method},
  author={Nenkova, Ani and Passonneau, Rebecca J},
  booktitle={Proceedings of the human language technology conference of the north american chapter of the association for computational linguistics: Hlt-naacl 2004},
  pages={145--152},
  year={2004}
}

@inproceedings{liu2023revisiting,
  title={Revisiting the gold standard: Grounding summarization evaluation with robust human evaluation},
  author={Liu, Yixin and Fabbri, Alex and Liu, Pengfei and Zhao, Yilun and Nan, Linyong and Han, Ruilin and Han, Simeng and Joty, Shafiq and Wu, Chien-Sheng and Xiong, Caiming and others},
  booktitle={Proceedings of the 61st Annual Meeting of the Association for Computational Linguistics (Volume 1: Long Papers)},
  pages={4140--4170},
  year={2023}
}

@article{shimoyama2009rat,
  title={The rat genome database curators: who, what, where, why},
  author={Shimoyama, Mary and Hayman, G Thomas and Laulederkind, Stanley JF and Nigam, Rajni and Lowry, Timothy F and Petri, Victoria and Smith, Jennifer R and Wang, Shur-Jen and Munzenmaier, Diane H and Dwinell, Melinda R and others},
  journal={PLoS computational biology},
  volume={5},
  number={11},
  pages={e1000582},
  year={2009},
  publisher={Public Library of Science, San Francisco, USA}
}

@article{mi2019panther,
  title={PANTHER version 14: more genomes, a new PANTHER GO-slim and improvements in enrichment analysis tools},
  author={Mi, Huaiyu and Muruganujan, Anushya and Ebert, Dustin and Huang, Xiaosong and Thomas, Paul D},
  journal={Nucleic acids research},
  volume={47},
  number={D1},
  pages={D419--D426},
  year={2019},
  publisher={Oxford University Press}
}

@article{greene2015understanding,
  title={Understanding multicellular function and disease with human tissue-specific networks},
  author={Greene, Casey S and Krishnan, Arjun and Wong, Aaron K and Ricciotti, Emanuela and Zelaya, Rene A and Himmelstein, Daniel S and Zhang, Ran and Hartmann, Boris M and Zaslavsky, Elena and Sealfon, Stuart C and others},
  journal={Nature genetics},
  volume={47},
  number={6},
  pages={569--576},
  year={2015},
  publisher={Nature Publishing Group US, New York}
}

@article{goh2007human,
  title={The human disease network},
  author={Goh, Kwang-Il and Cusick, Michael E and Valle, David and Childs, Barton and Vidal, Marc and Barab{\'a}si, Albert-L{\'a}szl{\'o}},
  journal={Proceedings of the National Academy of Sciences},
  volume={104},
  number={21},
  pages={8685--8690},
  year={2007},
  publisher={National Academy of Sciences}
}

@article{hanley1982meaning,
  title={The meaning and use of the area under a receiver operating characteristic (ROC) curve.},
  author={Hanley, James A and McNeil, Barbara J},
  journal={Radiology},
  volume={143},
  number={1},
  pages={29--36},
  year={1982}
}

@article{cao2022multi,
  title={Multi-omics single-cell data integration and regulatory inference with graph-linked embedding},
  author={Cao, Zhi-Jie and Gao, Ge},
  journal={Nature biotechnology},
  volume={40},
  number={10},
  pages={1458--1466},
  year={2022},
  publisher={Nature Publishing Group US, New York}
}

@inproceedings{vinh2009information,
  title={Information theoretic measures for clusterings comparison: is a correction for chance necessary?},
  author={Vinh, Nguyen Xuan and Epps, Julien and Bailey, James},
  booktitle={Proceedings of the 26th annual international conference on machine learning},
  pages={1073--1080},
  year={2009}
}

@inproceedings{van1979information,
  title={Information retrieval: theory and practice},
  author={Van Rijsbergen, C},
  booktitle={Proceedings of the joint IBM/University of Newcastle upon tyne seminar on data base systems},
  volume={79},
  pages={1--14},
  year={1979},
  organization={Butterworth-Heinemann, Oxford, UK}
}

@article{robertson2017comprehensive,
  title={Comprehensive molecular characterization of muscle-invasive bladder cancer},
  author={Robertson, A Gordon and Kim, Jaegil and Al-Ahmadie, Hikmat and Bellmunt, Joaquim and Guo, Guangwu and Cherniack, Andrew D and Hinoue, Toshinori and Laird, Peter W and Hoadley, Katherine A and Akbani, Rehan and others},
  journal={Cell},
  volume={171},
  number={3},
  pages={540--556},
  year={2017},
  publisher={Elsevier}
}

@article{cancer2012comprehensive,
  title={Comprehensive molecular portraits of human breast tumours},
  author={{The Cancer Genome Atlas Network}},
  journal={Nature},
  volume={490},
  number={7418},
  pages={61--70},
  year={2012}
}

@article{ceccarelli2016molecular,
  title={Molecular profiling reveals biologically discrete subsets and pathways of progression in diffuse glioma},
  author={Ceccarelli, Michele and Barthel, Floris P and Malta, Tathiane M and Sabedot, Thais S and Salama, Sofie R and Murray, Bradley A and Morozova, Olena and Newton, Yulia and Radenbaugh, Amie and Pagnotta, Stefano M and others},
  journal={Cell},
  volume={164},
  number={3},
  pages={550--563},
  year={2016},
  publisher={Elsevier}
}

@article{harrell1996multivariable,
  title={Multivariable prognostic models: issues in developing models, evaluating assumptions and adequacy, and measuring and reducing errors},
  author={Harrell Jr, Frank E and Lee, Kerry L and Mark, Daniel B},
  journal={Statistics in medicine},
  volume={15},
  number={4},
  pages={361--387},
  year={1996},
  publisher={Wiley Online Library}
}

@article{fleming2014systematic,
  title={Systematic reviews published in higher impact clinical journals were of higher quality},
  author={Fleming, Padhraig S and Koletsi, Despina and Seehra, Jadbinder and Pandis, Nikolaos},
  journal={Journal of clinical epidemiology},
  volume={67},
  number={7},
  pages={754--759},
  year={2014},
  publisher={Elsevier}
}

@article{heidenreich2023study,
  title={Study results from journals with a higher impact factor are closer to “truth”: a meta-epidemiological study},
  author={Heidenreich, Andreas and Eisemann, Nora and Katalinic, Alexander and H{\"u}bner, Joachim},
  journal={Systematic Reviews},
  volume={12},
  number={1},
  pages={8},
  year={2023},
  publisher={Springer}
}

@article{hirsch2005index,
  title={An index to quantify an individual's scientific research output},
  author={Hirsch, Jorge E},
  journal={Proceedings of the National academy of Sciences},
  volume={102},
  number={46},
  pages={16569--16572},
  year={2005},
  publisher={National Academy of Sciences}
}

@article{guo2025deepseek,
  title={DeepSeek-R1 incentivizes reasoning in LLMs through reinforcement learning},
  author={Guo, Daya and Yang, Dejian and Zhang, Haowei and Song, Junxiao and Wang, Peiyi and Zhu, Qihao and Xu, Runxin and Zhang, Ruoyu and Ma, Shirong and Bi, Xiao and others},
  journal={Nature},
  volume={645},
  number={8081},
  pages={633--638},
  year={2025},
  publisher={Nature Publishing Group UK, London}
}

@article{zeng2026glm,
  title={Glm-5: from vibe coding to agentic engineering},
  author={Zeng, Aohan and Lv, Xin and Hou, Zhenyu and Du, Zhengxiao and Zheng, Qinkai and Chen, Bin and Yin, Da and Ge, Chendi and Huang, Chenghua and Xie, Chengxing and others},
  journal={arXiv preprint arXiv:2602.15763},
  year={2026}
}

@misc{moonshot2026kimik26,
  author       = {{Moonshot AI}},
  title        = {{Kimi-K2.6}},
  year         = {2026},
  howpublished = {Hugging Face model card},
  url          = {https://huggingface.co/moonshotai/Kimi-K2.6},
  note         = {Accessed 7 December 2026}
}

@inproceedings{macqueen1967some,
  author    = {MacQueen, J.},
  title     = {Some methods for classification and analysis of multivariate observations},
  booktitle = {Proceedings of the Fifth Berkeley Symposium on Mathematical Statistics and Probability},
  year      = {1967},
  volume    = {1},
  pages     = {281--297},
  publisher = {University of California Press}
}

@article{cox1972regression,
  title={Regression models and life-tables},
  author={Cox, David R},
  journal={Journal of the royal statistical society: Series B (methodological)},
  volume={34},
  number={2},
  pages={187--202},
  year={1972},
  publisher={Wiley Online Library}
}

@article{verweij1994penalized,
  title={Penalized likelihood in Cox regression},
  author={Verweij, Pierre JM and Van Houwelingen, Hans C},
  journal={Statistics in medicine},
  volume={13},
  number={23-24},
  pages={2427--2436},
  year={1994},
  publisher={Wiley Online Library}
}

@article{pearson1901liii,
  title={LIII. On lines and planes of closest fit to systems of points in space},
  author={Pearson, Karl},
  journal={The London, Edinburgh, and Dublin philosophical magazine and journal of science},
  volume={2},
  number={11},
  pages={559--572},
  year={1901},
  publisher={Taylor \& Francis}
}

\end{document}


\maketitle
\section*{Supplementary Tables}

\begin{table}[H]
\centering
\caption{
\textbf{GeneScholar summary sentences for ACAT1.}
As an example, all source sentences and verified claims supporting S1 are listed in Supplementary Table~\ref{tab:acat1_evidence_alignment}.
}
\label{tab:acat1_summary_sentences}

\small
\begin{tabular}{p{0.12\linewidth} p{0.80\linewidth}}
\hline
\textbf{Sentence ID} & \textbf{Summary sentence} \\
\hline

S1 &
ACAT1, also known as T2 or MAT, is a mitochondrial enzyme that was cloned and sequenced, revealing a precursor with a leader peptide and a mature subunit, and it functions in the ketogenic pathway. \\

\addlinespace[0.45em]

S2 &
ACAT1 acts as an acetyltransferase for PDHA1 and PDP1, with its recruitment to the pyruvate dehydrogenase complex regulated by PDP1 phosphorylation. \\

\addlinespace[0.45em]

S3 &
In prostate cancer, ACAT1 expression is elevated in aggressive disease, predicts recurrence, and is regulated by SIRT5, which promotes cancer cell proliferation, migration, and invasion via the MAPK pathway. \\

\addlinespace[0.45em]

S4 &
Conversely, in gastric cancer, ACAT1 expression is lower in late-stage tumors and has tumor-suppressive effects by inhibiting epithelial-mesenchymal transition and tumor growth. \\

\addlinespace[0.45em]

S5 &
ACAT1 also contributes to doxorubicin resistance in uterine cancer by increasing cell viability and decreasing apoptosis. \\

\addlinespace[0.45em]

S6 &
Additionally, mutations in ACAT1 cause 3-ketothiolase deficiency, with specific mutations leading to loss of enzyme function. \\

\hline
\end{tabular}
\end{table}

\begin{table}[H]
\centering
\caption{
\textbf{Example of sentence-level evidence alignment for the GeneScholar summary of ACAT1.}
For summary sentence S1 in Supplementary Table~\ref{tab:acat1_summary_sentences}, the table lists all eight distinct source sentences and nine verified claims across the five supporting publications.
}
\label{tab:acat1_evidence_alignment}

\small
\begin{tabular}{
p{0.24\linewidth}
p{0.41\linewidth}
p{0.29\linewidth}
}
\hline
\textbf{Publication} &
\textbf{Source sentence} &
\textbf{Verified claim} \\
\hline

PMID 1979337: Molecular cloning and sequence of the complementary DNA encoding human mitochondrial acetoacetyl-coenzyme A thiolase and study of the variant enzymes in cultured fibroblasts from patients with 3-ketothiolase deficiency. &
\multicolumn{2}{l}{%
\begin{tabular}[t]{@{}p{0.41\linewidth} p{0.29\linewidth}@{}}
Complementary DNAs encoding the precursor of human hepatic mitochondrial acetoacetyl-CoA thiolase (T2) (EC 2.3.1.9) were cloned and sequenced. &
Complementary DNAs encoding the precursor of human hepatic mitochondrial acetoacetyl-CoA thiolase (T2) were cloned and sequenced. \\
\addlinespace[0.75em]
The cDNA inserts in these clones were 1,518 bases in length when overlapped, and encoded the 427-amino acid precursor of this enzyme (45,199 mol wt). &
The cDNA inserts in these clones were 1,518 bases in length when overlapped, and encoded the 427-amino acid precursor of T2 (45,199 mol wt). \\
\addlinespace[0.75em]
This amino acid sequence included a 33-residue leader peptide moiety and a 394-amino acid subunit of the mature enzyme (41,385 mol wt). &
The amino acid sequence of T2 included a 33-residue leader peptide moiety and a 394-amino acid subunit of the mature enzyme (41,385 mol wt).
\end{tabular}%
} \\

\addlinespace[1.25em]

PMID 1684944: Structure and expression of the human mitochondrial acetoacetyl-CoA thiolase-encoding gene. &
\multicolumn{2}{l}{%
\begin{tabular}[t]{@{}p{0.41\linewidth} p{0.29\linewidth}@{}}
To examine 3-ketothiolase deficiency at the gene level, we analyzed the structure of the human mitochondrial acetoacetyl-CoA thiolase (MAT; EC 2.3.1.9)-encoding gene (MAT). &
The MAT gene encodes mitochondrial acetoacetyl-CoA thiolase. \\
\addlinespace[0.75em]
From the genomic library of a normal subject in lambda EMBL3, we isolated seven overlapping clones covering the entire length of MAT and the structural organization was determined. &
Seven overlapping clones covering the entire length of the MAT gene were isolated from the genomic library of a normal subject in lambda EMBL3.\par\vspace{0.35em}
The structural organization of the MAT gene was determined.
\end{tabular}%
} \\

\addlinespace[1.25em]

PMID 23443136: Quantitative proteomics reveals that enzymes of the ketogenic pathway are associated with prostate cancer progression. &
After analyzing the remaining enzymes of this pathway (ACAT1, BDH1, HMGCL, and OXCT1), we observed increased expression of these proteins in the LNCaP-SF cells, which was further verified using Western blotting. &
ACAT1 is an enzyme of the ketogenic pathway. \\

\addlinespace[1.25em]

PMID 24486017: Tyr phosphorylation of PDP1 toggles recruitment between ACAT1 and SIRT3 to regulate the pyruvate dehydrogenase complex. &
Moreover, we identified mitochondrial ACAT1 and SIRT3 as the upstream acetyltransferase and deacetylase, respectively, of PDHA1 and PDP1, while knockdown of ACAT1 attenuates tumor growth. &
ACAT1 is mitochondrial. \\

\addlinespace[1.25em]

PMID 25639359: Mitochondrial proteomics with siRNA knockdown to reveal ACAT1 and MDH2 in the development of doxorubicin-resistant uterine cancer. &
Mitochondrial proteins such as acetyl-CoA acetyltransferase (ACAT1) and malate dehydrogenase (MDH2) have not been reported with the roles on the formation of doxorubicin resistance in our knowledge. &
ACAT1 is a mitochondrial protein. \\

\hline
\end{tabular}
\end{table}

\begin{table}[H]
\centering
\footnotesize
\setlength{\tabcolsep}{4.5pt}
\renewcommand{\arraystretch}{1.3}
\caption{\textbf{Analysis of the three genes without GeneScholar summaries.}
For each gene, the input publications provided no unambiguous evidence for the target gene, so the extractor produced no claims for downstream verification and aggregation.}
\label{tab:zero-claim-genes}
\begin{tabularx}{\textwidth}{
@{}
L{2.4cm}
L{2.3cm}
L{1.5cm}
L{2.6cm}
Y
@{}
}
\toprule
\textbf{Target gene} &
\textbf{Alternative gene names} &
\textbf{PMID} &
\textbf{PubTator-matched text} &
\textbf{Reason for absence of summary} \\
\midrule
\multirow{3}{2.4cm}{MT-TG\\(NCBI Gene ID: 4563)} &
\multirow{3}{2.3cm}{MTTG; trnG} &
16784756 &
\texttt{tRNA} &
\textbf{Incorrect target-gene match.}
PubTator matched \texttt{tRNA} within \texttt{tRNA(Gln)} and associated the publication with MT-TG, whereas mitochondrial tRNA-Gln corresponds to MT-TQ. \\
&&
19376484 &
\texttt{tRNA} &
\textbf{Incorrect target-gene match.}
PubTator matched generic \texttt{tRNA} mentions as well as \texttt{tRNA} within \texttt{tRNA(Glu)} and associated the publication with MT-TG, whereas the publication concerns mitochondrial tRNA-Glu (MT-TE). \\
&&
28849157 &
\texttt{tRNA} &
\textbf{Incorrect target-gene match.}
PubTator associated a generic \texttt{tRNA} mention with MT-TG, whereas the publication concerns mitochondrial tRNA-Gln (MT-TQ). \\
\midrule
PITX1-AS1\\(NCBI Gene ID: 100996485) &
C5orf66 &
34431063 &
\texttt{C5orf66} &
\textbf{Incorrect target-gene match.}
PubTator matched \texttt{C5orf66} within \texttt{C5orf66-AS1} and associated the publication with PITX1-AS1. Although C5orf66 is an alternative name for PITX1-AS1, C5orf66-AS1 refers to EPIST (NCBI Gene ID: 101927953). \\
\midrule
SCAANT1\\(NCBI Gene ID: 100861563) &
ATXN7-AS1 &
27338628 &
\texttt{SCAANT1} &
\textbf{Ambiguous target-gene match.}
PubTator matched \texttt{SCAANT1} within \texttt{SCAANT1-AS} and associated the publication with SCAANT1. However, \texttt{SCAANT1-AS} is not a standard gene symbol or a recognized alternative name for SCAANT1, so whether it refers to SCAANT1 is unclear. \\
\bottomrule
\end{tabularx}
\end{table}

\clearpage

\begin{table}[H]
\centering

\caption{\textbf{Definitions and scoring criteria for the five dimensions used in LLM-based summary evaluation.} Each dimension is scored using integers from 1 to 10, and rubric anchors are defined at 1, 2, 4, 6, 8, and 10.}
\label{tab:evaluation-rubric}

\begingroup
\footnotesize
\setlength{\tabcolsep}{0pt}
\renewcommand{\arraystretch}{1.08}

\newcommand{\scoreitem}[2]{%
  \noindent
  \hangindent=2.0em
  \hangafter=1
  \makebox[1.55em][r]{\textbf{#1}:}\hspace{0.45em}#2\par
  \vspace{0.08em}%
}
\newcommand{\lastscoreitem}[2]{%
  \noindent
  \hangindent=2.0em
  \hangafter=1
  \makebox[1.55em][r]{\textbf{#1}:}\hspace{0.45em}#2%
}

\begin{tabularx}{\textwidth}{
@{}
>{\bfseries\raggedright\arraybackslash}p{0.18\textwidth}
@{\hspace{1em}}
>{\raggedright\arraybackslash}p{0.27\textwidth}
@{\hspace{1em}}
>{\raggedright\arraybackslash}X
@{}
}
\toprule
Dimension &
Definition &
Scoring criteria \\
\midrule

Coverage &
How comprehensively the summary captures the major known biological
attributes of the gene relative to its known complexity. Potential
categories, when applicable, include molecular identity, gene or protein
products, localization, biological function, molecular mechanism,
pathways, interaction partners, expression or tissue specificity,
disease associations, and biomarker or therapeutic relevance. &
\scoreitem{10}{Nearly all major known biological aspects are covered without significant omissions.}
\scoreitem{8}{Most important aspects are covered, but one notable category is missing.}
\scoreitem{6}{Core function and some supporting context are covered, but multiple important areas remain unexplored.}
\scoreitem{4}{Only a limited subset of known biology is covered.}
\scoreitem{2}{Coverage is extremely sparse.}
\lastscoreitem{1}{Nearly no meaningful biological information is provided.}
\\

\addlinespace[0.65em]

Granularity &
How appropriately detailed and biologically informative the summary is,
including whether it extends beyond broad functional labels to provide
meaningful mechanistic insight. &
\scoreitem{10}{Rich mechanistic detail is presented across multiple biological levels and integrated into a coherent account.}
\scoreitem{8}{Strong detail is provided with only minor imbalance.}
\scoreitem{6}{Moderate detail and some mechanisms are included, but the description remains partly generic.}
\scoreitem{4}{Statements are mostly broad and contain limited mechanistic information.}
\scoreitem{2}{The description is very shallow.}
\lastscoreitem{1}{The description is essentially content-free.}
\\

\addlinespace[0.65em]

Structure &
How well organized, readable, and logically structured the summary is. &
\scoreitem{10}{Organization is excellent, progression is clear, and redundancy is minimal.}
\scoreitem{8}{The summary is generally well structured with minor weaknesses.}
\scoreitem{6}{The summary is understandable but somewhat disorganized.}
\scoreitem{4}{Information is present but difficult to follow.}
\scoreitem{2}{The summary is fragmented or poorly organized.}
\lastscoreitem{1}{The summary is unreadable or nonsensical.}
\\

\addlinespace[0.65em]

Contextualization &
How effectively the summary connects individual biological facts into a
broader biological system. &
\scoreitem{10}{System-level integration is strong, and biological relationships and causal links are clear.}
\scoreitem{8}{Integration is good, but some relationship detail is missing.}
\scoreitem{6}{Some biological context is provided, but relationships remain incomplete.}
\scoreitem{4}{Pathways or diseases are mentioned without explaining their relevance.}
\scoreitem{2}{The summary consists mostly of isolated facts.}
\lastscoreitem{1}{No contextual information is provided.}
\\

\addlinespace[0.65em]

Actionability &
How useful the summary is for downstream use by experimental, clinical,
or computational researchers. Genes without known clinical relevance are
not penalized because actionability may arise from experimental or
computational utility. &
\scoreitem{10}{The summary is highly useful for multiple downstream applications.}
\scoreitem{8}{It is strongly useful for at least one audience and moderately useful for others.}
\scoreitem{6}{It is useful but provides limited actionable insight.}
\scoreitem{4}{It is mostly descriptive and offers little downstream utility.}
\scoreitem{2}{It has minimal practical value.}
\lastscoreitem{1}{It has no meaningful utility.}
\\

\bottomrule
\end{tabularx}

\endgroup

\end{table}

\begin{table}[t]
\centering
\caption{\textbf{Breakdown of genes for which GeneScholar received a lower Overall score than database summaries.}
A gene was included when at least one evaluator assigned its GeneScholar summary
a strictly lower Overall score than at least one available NCBI Gene or UniProt
summary. Percentages are calculated relative to all 4,064 included genes.}
\label{tab:supp-nonfirst}

\begingroup
\renewcommand{\arraystretch}{1.12}

\begin{tabularx}{\linewidth}{@{}X@{\hspace{2.5em}}r@{\hspace{2.5em}}r@{}}
\toprule
Category & Number of genes & Percentage (\%) \\
\midrule
\textbf{All included genes} & \textbf{4,064} & \textbf{100.0} \\
\midrule

\multicolumn{3}{@{}l}{\textbf{By evaluator}} \\
\addlinespace[0.2em]
\hspace{1.2em}Scored lower by exactly one evaluator & 1,569 & 38.6 \\
\hspace{2.6em}DeepSeek-R1 & 271 & 6.7 \\
\hspace{2.6em}GLM-5.1 & 847 & 20.8 \\
\hspace{2.6em}Kimi-K2.6 & 451 & 11.1 \\
\addlinespace[0.4em]
\hspace{1.2em}Scored lower by exactly two evaluators & 1,007 & 24.8 \\
\hspace{2.6em}DeepSeek-R1 and GLM-5.1 & 292 & 7.2 \\
\hspace{2.6em}DeepSeek-R1 and Kimi-K2.6 & 293 & 7.2 \\
\hspace{2.6em}GLM-5.1 and Kimi-K2.6 & 422 & 10.4 \\
\addlinespace[0.4em]
\hspace{1.2em}Scored lower by all three evaluators & 1,488 & 36.6 \\
\addlinespace[0.2em]

\midrule
\multicolumn{3}{@{}l}{\textbf{By database summary}} \\
\addlinespace[0.2em]
\hspace{1.2em}Scored lower than NCBI Gene only & 703 & 17.3 \\
\addlinespace[0.4em]
\hspace{1.2em}Scored lower than UniProt only & 2,914 & 71.7 \\
\addlinespace[0.4em]
\hspace{1.2em}Scored lower than both NCBI Gene and UniProt & 447 & 11.0 \\
\hspace{2.6em}By the same evaluator & 432 & 10.6 \\
\hspace{2.6em}By different evaluators & 15 & 0.4 \\

\bottomrule
\end{tabularx}

\endgroup
\end{table}

\clearpage

\begin{table}[htbp]
  \centering
  \caption{\textbf{Interaction-prediction results across four benchmarks.}
  For each summary source, Mean $\pm$ s.d.\ denotes the mean and standard deviation of the area under the receiver operating characteristic curve (AUROC) across five-fold gene-partition cross-validation, whereas Pooled denotes the AUROC computed from the combined out-of-fold test predictions across all five folds. The $\Delta$ column gives the mean AUROC of GeneScholar minus the higher mean AUROC between NCBI Gene and UniProt before rounding to four decimal places. Bold type denotes the highest mean AUROC within each benchmark and embedding model.}
  \label{tab:interaction-auroc}
  \begingroup
  \footnotesize
  \setlength{\tabcolsep}{3.5pt}
  \renewcommand{\arraystretch}{1.12}
  \begin{tabular*}{\linewidth}{@{\extracolsep{\fill}}lccccccc@{}}
    \toprule
    & \multicolumn{2}{c}{GeneScholar} & \multicolumn{2}{c}{NCBI Gene} & \multicolumn{2}{c}{UniProt} & \\
    \cmidrule(lr){2-3} \cmidrule(lr){4-5} \cmidrule(lr){6-7}
    Embedding model & Mean $\pm$ s.d. & Pooled & Mean $\pm$ s.d. & Pooled & Mean $\pm$ s.d. & Pooled & $\Delta$ \\
    \midrule
    \multicolumn{8}{@{}l@{}}{\textbf{GGI}} \\
    \addlinespace[0.15em]
    \hspace{1.2em}BioMedLM & \textbf{0.7012 $\pm$ 0.0104} & 0.7008 & 0.6584 $\pm$ 0.0055 & 0.6566 & 0.6190 $\pm$ 0.0119 & 0.6189 & $+$0.0428 \\
    \hspace{1.2em}BioMistral & \textbf{0.6171 $\pm$ 0.0130} & 0.6169 & 0.5836 $\pm$ 0.0190 & 0.5839 & 0.5712 $\pm$ 0.0100 & 0.5719 & $+$0.0335 \\
    \hspace{1.2em}Qwen3-Embedding & \textbf{0.6515 $\pm$ 0.0116} & 0.6509 & 0.6204 $\pm$ 0.0126 & 0.6205 & 0.6005 $\pm$ 0.0096 & 0.6011 & $+$0.0311 \\
    \addlinespace[0.45em]
    \multicolumn{8}{@{}l@{}}{\textbf{Lit-BM}} \\
    \addlinespace[0.15em]
    \hspace{1.2em}BioMedLM & \textbf{0.5622 $\pm$ 0.0376} & 0.5646 & 0.5198 $\pm$ 0.0268 & 0.5215 & 0.5486 $\pm$ 0.0333 & 0.5484 & $+$0.0135 \\
    \hspace{1.2em}BioMistral & \textbf{0.5952 $\pm$ 0.0286} & 0.5968 & 0.5325 $\pm$ 0.0366 & 0.5322 & 0.5610 $\pm$ 0.0235 & 0.5608 & $+$0.0342 \\
    \hspace{1.2em}Qwen3-Embedding & \textbf{0.5948 $\pm$ 0.0291} & 0.5952 & 0.5437 $\pm$ 0.0415 & 0.5485 & 0.5870 $\pm$ 0.0411 & 0.5860 & $+$0.0078 \\
    \addlinespace[0.45em]
    \multicolumn{8}{@{}l@{}}{\textbf{HuRI}} \\
    \addlinespace[0.15em]
    \hspace{1.2em}BioMedLM & \textbf{0.5411 $\pm$ 0.0199} & 0.5437 & 0.5389 $\pm$ 0.0204 & 0.5376 & 0.5287 $\pm$ 0.0192 & 0.5299 & $+$0.0021 \\
    \hspace{1.2em}BioMistral & \textbf{0.5397 $\pm$ 0.0168} & 0.5392 & 0.5216 $\pm$ 0.0339 & 0.5227 & 0.5221 $\pm$ 0.0173 & 0.5230 & $+$0.0176 \\
    \hspace{1.2em}Qwen3-Embedding & \textbf{0.5322 $\pm$ 0.0092} & 0.5317 & 0.5221 $\pm$ 0.0043 & 0.5211 & 0.5263 $\pm$ 0.0222 & 0.5276 & $+$0.0059 \\
    \addlinespace[0.45em]
    \multicolumn{8}{@{}l@{}}{\textbf{HumanBase heart network}} \\
    \addlinespace[0.15em]
    \hspace{1.2em}BioMedLM & \textbf{0.5898 $\pm$ 0.0081} & 0.5898 & 0.5747 $\pm$ 0.0060 & 0.5743 & 0.5670 $\pm$ 0.0079 & 0.5674 & $+$0.0151 \\
    \hspace{1.2em}BioMistral & \textbf{0.5737 $\pm$ 0.0118} & 0.5736 & 0.5626 $\pm$ 0.0088 & 0.5624 & 0.5479 $\pm$ 0.0112 & 0.5476 & $+$0.0110 \\
    \hspace{1.2em}Qwen3-Embedding & \textbf{0.5843 $\pm$ 0.0137} & 0.5842 & 0.5657 $\pm$ 0.0094 & 0.5653 & 0.5594 $\pm$ 0.0155 & 0.5606 & $+$0.0186 \\
    \bottomrule
  \end{tabular*}
  \endgroup
\end{table}

\begin{table}[htbp]
    \centering
    \caption{\textbf{Single-cell evaluation results across summary sources.}
    Values are reported as mean $\pm$ s.d.\ across ten repeated evaluations. Clustering was evaluated by adjusted mutual information (AMI), and cell-type annotation and phenotype classification were evaluated by the weighted $F_1$ score. Higher values indicate better performance, and bold type denotes the highest mean score for each dataset, task, and embedding model.}
    \label{tab:single-cell-results}
    \begingroup
    \small
    \renewcommand{\arraystretch}{1.12}
    \begin{tabular*}{\linewidth}{@{\extracolsep{\fill}}lccc@{}}
        \toprule
        Embedding model & GeneScholar & NCBI Gene & UniProt \\
        \midrule
        \multicolumn{4}{@{}l@{}}{\textbf{PBMC 10k: cell-type clustering} (AMI)} \\
        \addlinespace[0.15em]
        \hspace{1.2em}BioMedLM & \textbf{0.3278 $\pm$ 0.0092} & 0.2433 $\pm$ 0.0061 & 0.3047 $\pm$ 0.0079 \\
        \hspace{1.2em}BioMistral & \textbf{0.3230 $\pm$ 0.0096} & 0.2459 $\pm$ 0.0040 & 0.2978 $\pm$ 0.0082 \\
        \hspace{1.2em}Qwen3-Embedding & \textbf{0.3192 $\pm$ 0.0160} & 0.2915 $\pm$ 0.0099 & 0.3090 $\pm$ 0.0091 \\
        \addlinespace[0.15em]
        \midrule
        \multicolumn{4}{@{}l@{}}{\textbf{PBMC 10k: cell-type annotation} (weighted $F_1$)} \\
        \addlinespace[0.15em]
        \hspace{1.2em}BioMedLM & \textbf{0.6307 $\pm$ 0.0055} & 0.5867 $\pm$ 0.0097 & 0.6069 $\pm$ 0.0052 \\
        \hspace{1.2em}BioMistral & \textbf{0.6389 $\pm$ 0.0061} & 0.5724 $\pm$ 0.0080 & 0.6044 $\pm$ 0.0065 \\
        \hspace{1.2em}Qwen3-Embedding & \textbf{0.6496 $\pm$ 0.0092} & 0.6307 $\pm$ 0.0074 & 0.6381 $\pm$ 0.0080 \\
        \addlinespace[0.15em]
        \midrule
        \multicolumn{4}{@{}l@{}}{\textbf{Aorta: cell-type clustering} (AMI)} \\
        \addlinespace[0.15em]
        \hspace{1.2em}BioMedLM & \textbf{0.5392 $\pm$ 0.0221} & 0.4763 $\pm$ 0.0216 & 0.4815 $\pm$ 0.0189 \\
        \hspace{1.2em}BioMistral & \textbf{0.5242 $\pm$ 0.0153} & 0.4095 $\pm$ 0.0159 & 0.4707 $\pm$ 0.0243 \\
        \hspace{1.2em}Qwen3-Embedding & \textbf{0.5460 $\pm$ 0.0280} & 0.5074 $\pm$ 0.0209 & 0.5173 $\pm$ 0.0142 \\
        \addlinespace[0.15em]
        \midrule
        \multicolumn{4}{@{}l@{}}{\textbf{Aorta: cell-type annotation} (weighted $F_1$)} \\
        \addlinespace[0.15em]
        \hspace{1.2em}BioMedLM & \textbf{0.8764 $\pm$ 0.0058} & 0.8631 $\pm$ 0.0074 & 0.8687 $\pm$ 0.0065 \\
        \hspace{1.2em}BioMistral & \textbf{0.8752 $\pm$ 0.0037} & 0.8490 $\pm$ 0.0061 & 0.8656 $\pm$ 0.0067 \\
        \hspace{1.2em}Qwen3-Embedding & \textbf{0.8885 $\pm$ 0.0075} & 0.8804 $\pm$ 0.0063 & 0.8883 $\pm$ 0.0057 \\
        \addlinespace[0.15em]
        \midrule
        \multicolumn{4}{@{}l@{}}{\textbf{Aorta: phenotype clustering} (AMI)} \\
        \addlinespace[0.15em]
        \hspace{1.2em}BioMedLM & \textbf{0.1220 $\pm$ 0.0069} & 0.1182 $\pm$ 0.0039 & 0.1125 $\pm$ 0.0058 \\
        \hspace{1.2em}BioMistral & \textbf{0.1239 $\pm$ 0.0079} & 0.0841 $\pm$ 0.0103 & 0.0956 $\pm$ 0.0164 \\
        \hspace{1.2em}Qwen3-Embedding & \textbf{0.1214 $\pm$ 0.0053} & 0.1112 $\pm$ 0.0096 & 0.1147 $\pm$ 0.0029 \\
        \addlinespace[0.15em]
        \midrule
        \multicolumn{4}{@{}l@{}}{\textbf{Aorta: phenotype classification} (weighted $F_1$)} \\
        \addlinespace[0.15em]
        \hspace{1.2em}BioMedLM & \textbf{0.9140 $\pm$ 0.0052} & 0.9134 $\pm$ 0.0043 & 0.9016 $\pm$ 0.0043 \\
        \hspace{1.2em}BioMistral & 0.9271 $\pm$ 0.0046 & \textbf{0.9323 $\pm$ 0.0046} & 0.9130 $\pm$ 0.0043 \\
        \hspace{1.2em}Qwen3-Embedding & \textbf{0.9163 $\pm$ 0.0032} & 0.9092 $\pm$ 0.0044 & 0.9049 $\pm$ 0.0063 \\
        \bottomrule
    \end{tabular*}
    \endgroup
\end{table}

\begin{table}[htbp]
    \centering
    \caption{\textbf{Survival-prediction results across four cancer cohorts.}
    Values are reported as the mean $\pm$ s.d.\ of the test concordance index (C-index) across ten repeated 75\%/25\% train--test splits. Bold type denotes the highest C-index within each cohort and embedding model.}
    \label{tab:survival-results}
    \begingroup
    \small
    \renewcommand{\arraystretch}{1.12}
    \begin{tabular*}{\linewidth}{@{\extracolsep{\fill}}lccc@{}}
        \toprule
        Embedding model & GeneScholar & NCBI Gene & UniProt \\
        \midrule
        \multicolumn{4}{@{}l}{\textbf{TCGA-BLCA}} \\
        \hspace{1.2em}BioMedLM & \textbf{0.5973 $\pm$ 0.0354} & 0.5949 $\pm$ 0.0307 & 0.5718 $\pm$ 0.0498 \\
        \hspace{1.2em}BioMistral & \textbf{0.5854 $\pm$ 0.0392} & 0.5778 $\pm$ 0.0368 & 0.5840 $\pm$ 0.0327 \\
        \hspace{1.2em}Qwen3-Embedding & 0.5987 $\pm$ 0.0296 & 0.5915 $\pm$ 0.0373 & \textbf{0.6044 $\pm$ 0.0396} \\
        \addlinespace
        \multicolumn{4}{@{}l}{\textbf{TCGA-BRCA}} \\
        \hspace{1.2em}BioMedLM & \textbf{0.5604 $\pm$ 0.0698} & 0.5462 $\pm$ 0.0633 & 0.5298 $\pm$ 0.0768 \\
        \hspace{1.2em}BioMistral & \textbf{0.5528 $\pm$ 0.0507} & 0.5278 $\pm$ 0.0505 & 0.5267 $\pm$ 0.0704 \\
        \hspace{1.2em}Qwen3-Embedding & \textbf{0.5535 $\pm$ 0.0582} & 0.5401 $\pm$ 0.0551 & 0.5321 $\pm$ 0.0642 \\
        \addlinespace
        \multicolumn{4}{@{}l}{\textbf{CGGA}} \\
        \hspace{1.2em}BioMedLM & \textbf{0.7625 $\pm$ 0.0393} & 0.7444 $\pm$ 0.0289 & 0.7207 $\pm$ 0.0360 \\
        \hspace{1.2em}BioMistral & \textbf{0.7364 $\pm$ 0.0398} & 0.7103 $\pm$ 0.0344 & 0.7156 $\pm$ 0.0389 \\
        \hspace{1.2em}Qwen3-Embedding & 0.7431 $\pm$ 0.0343 & 0.7353 $\pm$ 0.0318 & \textbf{0.7518 $\pm$ 0.0369} \\
        \addlinespace
        \multicolumn{4}{@{}l}{\textbf{TCGA-GBMLGG}} \\
        \hspace{1.2em}BioMedLM & \textbf{0.8011 $\pm$ 0.0207} & 0.7903 $\pm$ 0.0238 & 0.7993 $\pm$ 0.0250 \\
        \hspace{1.2em}BioMistral & \textbf{0.8071 $\pm$ 0.0223} & 0.8034 $\pm$ 0.0249 & 0.8040 $\pm$ 0.0235 \\
        \hspace{1.2em}Qwen3-Embedding & \textbf{0.8005 $\pm$ 0.0229} & 0.8003 $\pm$ 0.0217 & 0.7985 $\pm$ 0.0220 \\
        \bottomrule
    \end{tabular*}
    \endgroup
\end{table}

\begin{table}[htbp]
  \centering
  \caption{\textbf{Overall score differences between GeneScholar and database summaries by relative summary length.}
  Relative summary length is calculated as the word-count ratio of the GeneScholar summary to the database summary, excluding gene metadata. For each database, genes with an available summary were divided into seven relative-length groups, where the $1\times$ group represents similar summary lengths. Within each group, $n$ denotes the number of genes, and Mean $\Delta$ denotes the mean difference in Overall score, calculated for each gene as the GeneScholar score minus the database summary score after averaging across the three evaluators. The bottom row reports totals and mean differences across all available genes for each database.}
  \label{tab:relative-length-scores}

  \begingroup
  \setlength{\tabcolsep}{8pt}
  \renewcommand{\arraystretch}{1.12}
  \begin{tabularx}{\linewidth}{@{}l*{4}{>{\raggedleft\arraybackslash}X}@{}}
    \toprule
    & \multicolumn{2}{c}{NCBI Gene} & \multicolumn{2}{c@{}}{UniProt} \\
    \cmidrule(lr){2-3} \cmidrule(l){4-5}
    Relative-length group & $n$ & Mean $\Delta$ & $n$ & Mean $\Delta$ \\
    \midrule
    $0.25\times$ & 323 & $-$0.08 & 238 & $-$2.31 \\
    $0.5\times$ & 707 & $+$1.59 & 1,047 & $-$0.88 \\
    $1\times$ & 3,560 & $+$2.37 & 2,933 & $+$0.48 \\
    $2\times$ & 6,784 & $+$3.16 & 4,065 & $+$1.95 \\
    $4\times$ & 4,734 & $+$4.30 & 3,595 & $+$3.52 \\
    $8\times$ & 1,510 & $+$5.16 & 2,148 & $+$4.84 \\
    $16\times$ & 397 & $+$5.82 & 1,364 & $+$5.89 \\
    \midrule
    \textbf{All available genes} & \textbf{18,015} & \textbf{$+$3.41} & \textbf{15,390} & \textbf{$+$2.53} \\
    \bottomrule
  \end{tabularx}
  \endgroup
\end{table}

\begin{table}[htbp]
    \centering
    \caption{\textbf{Statistics of the interaction-prediction benchmarks.}
    Each benchmark retains labeled gene pairs with both genes in the common set of 15,360 genes, and matched genes denote the unique genes across these pairs. Out-of-fold test pairs are summed across five-fold gene-partition cross-validation, in which each fold evaluates only pairs with both genes in its held-out gene set.}
    \label{tab:interaction-benchmarks}
    \begingroup
    \footnotesize
    \setlength{\tabcolsep}{4pt}
    \renewcommand{\arraystretch}{1.12}
    \begin{tabular*}{\linewidth}{@{}l@{\extracolsep{\fill}}rrrrrrr@{}}
        \toprule
        & & \multicolumn{3}{c}{Labeled pairs} & \multicolumn{3}{c}{Out-of-fold test pairs} \\
        \cmidrule(lr){3-5} \cmidrule(lr){6-8}
        Benchmark & Matched genes & Positive & Negative & Total & Positive & Negative & Total \\
        \midrule
        GGI & 9,846 & 130,691 & 107,058 & 237,749 & 26,070 & 21,359 & 47,429 \\
        Lit-BM & 2,983 & 4,276 & 4,276 & 8,552 & 1,189 & 785 & 1,974 \\
        HuRI & 6,738 & 32,416 & 32,416 & 64,832 & 6,804 & 6,466 & 13,270 \\
        HumanBase heart network & 11,757 & 50,000 & 50,000 & 100,000 & 10,218 & 10,102 & 20,320 \\
        \bottomrule
    \end{tabular*}
    \endgroup
\end{table}

\begin{table}[htbp]
    \centering
    \caption{\textbf{Statistics of the single-cell datasets.}
    Matched genes denote genes shared between each dataset and the common set of 15,360 genes. In Aorta, 13 unannotated cells were excluded from cell-type clustering and annotation, leaving 9,612 cells. NA denotes not applicable.}
    \label{tab:single-cell-datasets}
    \begingroup
    \small
    \renewcommand{\arraystretch}{1.12}
    \begin{tabular*}{\linewidth}{@{}l@{\extracolsep{\fill}}rrrr@{}}
        \toprule
        Dataset & Total cells & Matched genes & Annotated cell types & Phenotype groups \\
        \midrule
        PBMC 10k & 9,631 & 13,930 & 19 & NA \\
        Aorta & 9,625 & 13,588 & 11 & 4 \\
        \bottomrule
    \end{tabular*}
    \endgroup
\end{table}

\begin{table}[htbp]
    \centering
    \caption{\textbf{Statistics of the overall survival cohorts.}
    Matched genes denote genes shared between each cohort and the common set of 15,360 genes. In TCGA-GBMLGG, one patient with missing vital status was treated as right-censored.}
    \label{tab:survival-cohorts}
    \begingroup
    \small
    \renewcommand{\arraystretch}{1.12}
    \begin{tabular*}{\linewidth}{@{}l@{\extracolsep{\fill}}rrrrl@{}}
        \toprule
        Cohort & Patients & Matched genes & Deaths & Censored & Time unit \\
        \midrule
        TCGA-BLCA & 371 & 15,156 & 168 & 203 & Months \\
        TCGA-BRCA & 957 & 15,156 & 130 & 827 & Months \\
        CGGA & 313 & 13,207 & 218 & 95 & Days \\
        TCGA-GBMLGG & 695 & 15,294 & 249 & 446 & Days \\
        \bottomrule
    \end{tabular*}
    \endgroup
\end{table}

\clearpage
\section*{Supplementary Figures}

\begin{figure}[htbp]
  \centering
  \includegraphics[width=0.72\textwidth]{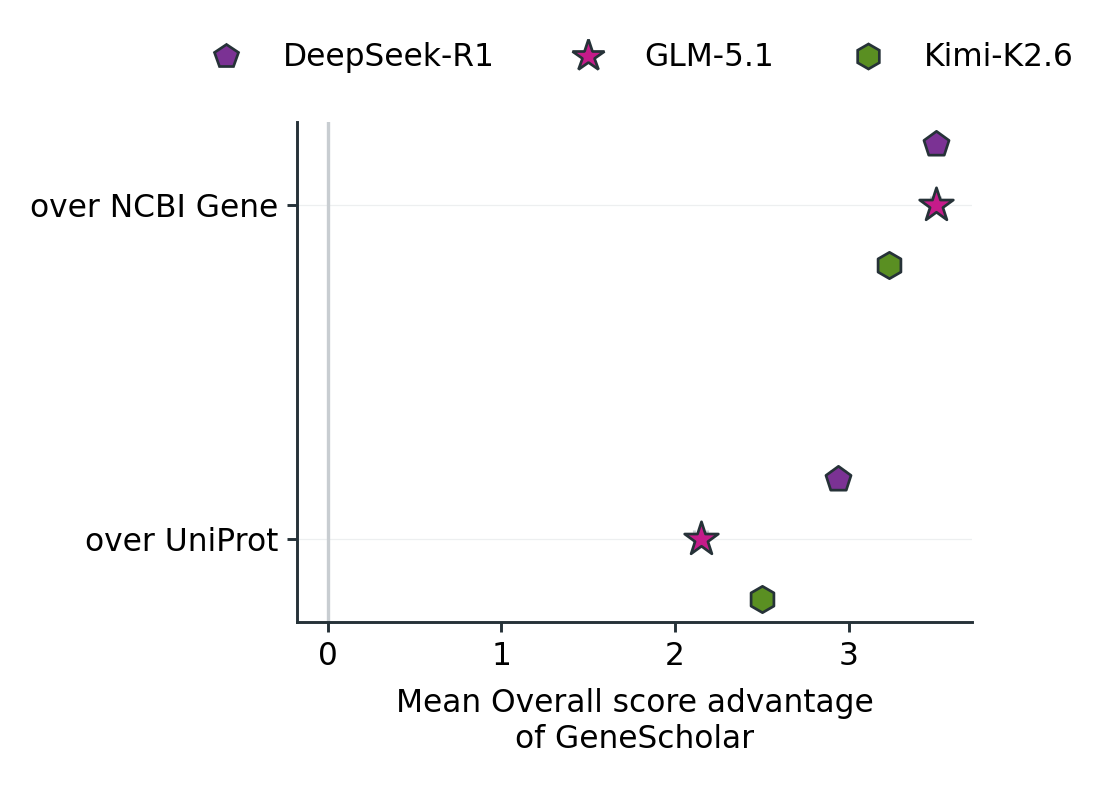}
  \caption{\textbf{Evaluator-specific mean Overall score advantages of GeneScholar over NCBI Gene and UniProt.} In comparisons with NCBI Gene ($n = 18{,}015$ genes) and UniProt ($n = 15{,}390$ genes), the points show GeneScholar's mean Overall score advantage, defined as the GeneScholar score minus the database score, for each of the three evaluators: DeepSeek-R1, GLM-5.1, and Kimi-K2.6.}
  \label{fig:evaluator-overall-advantage}
\end{figure}

\begin{figure}[htbp]
    \centering
    \includegraphics[width=0.7\textwidth]{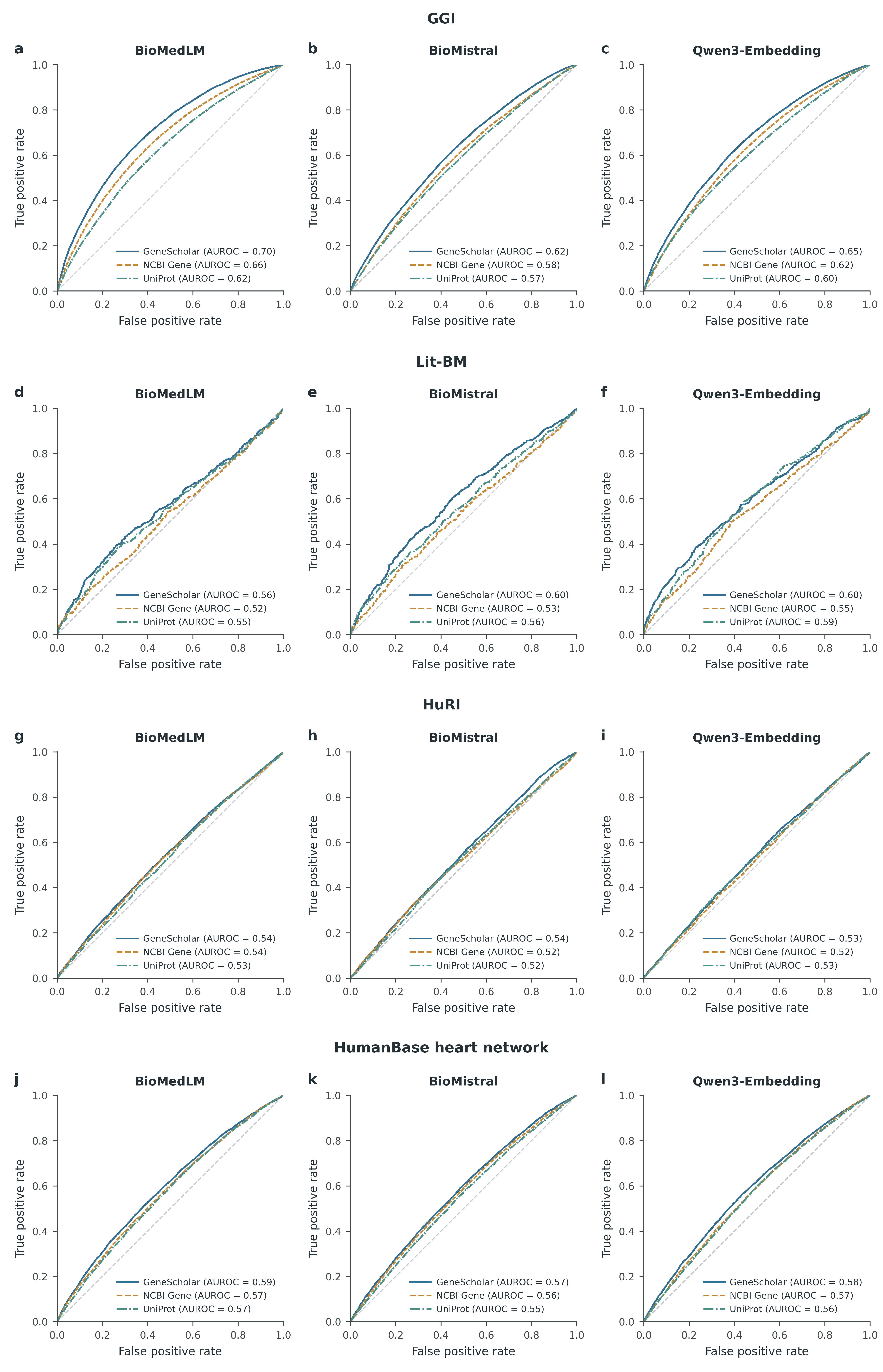}
    \caption{\textbf{Receiver operating characteristic (ROC) curves for interaction prediction across four benchmarks.}
    \textbf{a--l}, ROC curves for GeneScholar, NCBI Gene, and UniProt summaries embedded with BioMedLM, BioMistral, and Qwen3-Embedding on GGI (\textbf{a--c}), Lit-BM (\textbf{d--f}), HuRI (\textbf{g--i}), and the HumanBase heart network (\textbf{j--l}). For each benchmark and embedding model, the curve and pooled AUROC in the legend were computed from the combined out-of-fold test predictions across five-fold gene-partition cross-validation.}
    \label{fig:interaction-roc}
\end{figure}

\clearpage
